\documentclass[11pt]{article}
\ifdefined\pdfminorversion\pdfminorversion=7\relax\fi
\usepackage[preprint]{acl}
\usepackage{times,latexsym,booktabs,amsmath,amssymb,graphicx}
\usepackage[T1]{fontenc}
\usepackage[utf8]{inputenc}
\usepackage{microtype,placeins,stfloats,pifont}
\usepackage{xcolor}
\usepackage{tikz,pgfplots}
\pgfplotsset{compat=1.17}
\usetikzlibrary{arrows.meta,positioning,fit}

\title{EduGrade-All: Diagnosing Multimodal LLMs at Knowledge-Point Granularity on Authentic K--12 Student Work}
\newcommand{\EduIndex}[1]{\kern.065em\raisebox{.86ex}{\fontsize{7.3}{8}\selectfont #1}}
\author{Siyu Zhang\EduIndex{1,*}\hfil
  Hehao Qin\EduIndex{1,2,3,*}\hfil
  Rui Su\EduIndex{1,\textdagger}\hfil
  Songzhi Han\EduIndex{1}\hfil
  Jinyan Chen\EduIndex{1}\hfil
  Ni Ji\EduIndex{2}\hfil
  Yang Yang\EduIndex{1}\hfil
  Guanjun Jiang\EduIndex{1}}
\newcommand{\EduAffiliations}{%
  \EduIndex{1}\,Qwen Business Unit of Alibaba\quad
  \EduIndex{2}\,Chinese Institute for Brain Research, Beijing\quad
  \EduIndex{3}\,Peking University}
\hypersetup{pdftitle={EduGrade-All: Diagnosing Multimodal LLMs at Knowledge-Point Granularity on Authentic K-12 Student Work},
  pdfauthor={Siyu Zhang, Hehao Qin, Rui Su, Songzhi Han, Jinyan Chen, Ni Ji, Yang Yang, Guanjun Jiang}}

\begin{document}
\makeatletter
\renewcommand{\@maketitle}{%
  \vbox to \titlebox{%
    \hsize\textwidth\linewidth\hsize
    \vskip -21pt
    \hbox{\raisebox{6.2pt}{\includegraphics[width=142bp]{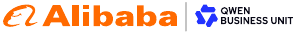}}%
      \hspace{13bp}\includegraphics[width=10mm]{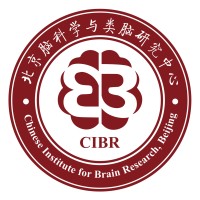}%
      \hspace{8bp}\raisebox{1.15bp}{\includegraphics[width=9.2mm]{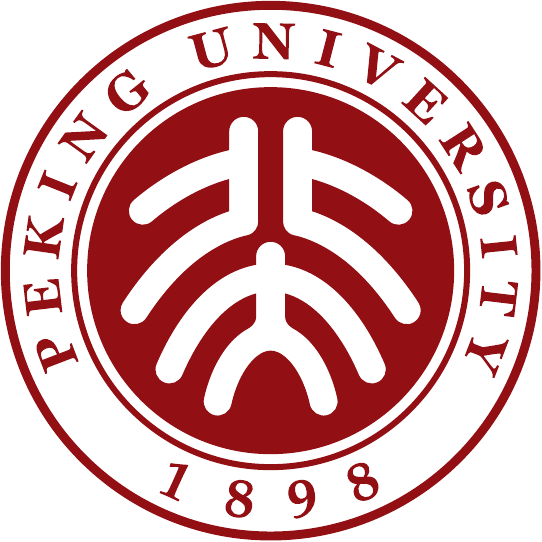}}}%
    \vskip 14pt
    {\centering\Large\bfseries\@title\par}%
    \vskip 14pt
    \nointerlineskip
    \hbox to \textwidth{\fontsize{10.25}{13}\selectfont\bfseries\@author}%
    \vskip 7pt
    \nointerlineskip
    \hbox to \textwidth{\hfil\fontsize{10}{12}\selectfont\EduAffiliations\hfil}%
    \vskip 4pt
    \nointerlineskip
    \hbox to \textwidth{\hfil\small\textsuperscript{*}\,Equal contribution.\hfil}%
    \vskip 2pt
    \nointerlineskip
    \hbox to \textwidth{\hfil\small\textsuperscript{\textdagger}\,Corresponding author.\hfil}%
    \vfil}
  \noindent\begin{minipage}{\textwidth}
    \captionsetup{type=figure}
    \centering
    \includegraphics[width=\linewidth]{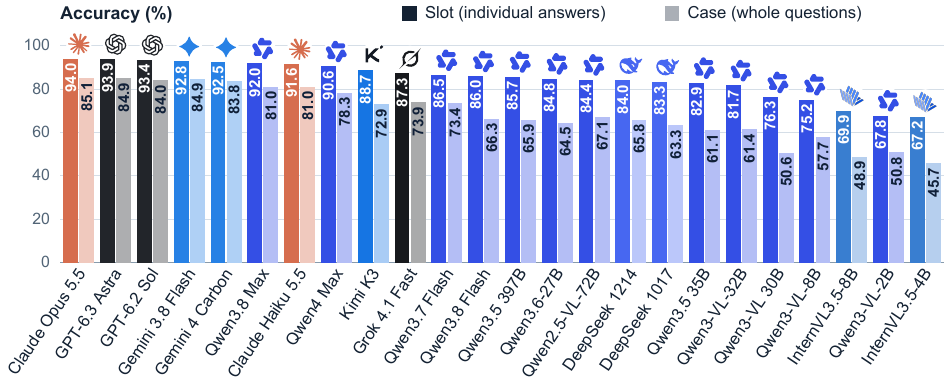}
    \caption{\textbf{From individual answers to complete exercises.} On Pub-2K (2,000 exercises), dark bars show accuracy on judged answers (Slot). Light bars show the share of fully graded exercises with every verdict correct (Case; Appendix Table~\ref{tab:pubden}).}
    \label{fig:pub}
  \end{minipage}\par
}
\makeatother

\setlength{\dbltextfloatsep}{12pt plus 2pt minus 2pt}
\setlength{\textfloatsep}{12pt plus 2pt minus 2pt}
\captionsetup{skip=6pt}

\setcounter{dbltopnumber}{1}
\maketitle

\begin{abstract}
\spaceskip=.245em plus .17em minus .11em\relax Multimodal Large Language Models (MLLMs) have achieved rapid progress across vision--language domains and are increasingly adopted for real-world applications such as automated schoolwork grading. Authentic homework grading demands end-to-end visual perception, answer-region grounding, problem solving, error verification, and---above all---mastery of underlying knowledge points. However, MLLMs have not been thoroughly examined on real grading tasks, leaving unclear how their competence varies across fine-grained curriculum knowledge. We introduce \textbf{EduGrade-All}, a K--12 grading benchmark of \textbf{28,911 authentic student exercises} (96,555 answer slots) across eight subject groups and 36 question types, anchored in a four-level knowledge graph compiled by expert teachers from 340 textbooks covering the full pre-university curriculum from primary school through pre-\emph{Gaokao} senior high, with real exercises systematically annotated across 1,224 concepts. Evaluating 24 proprietary and open-weight MLLMs across this pre-university scope, we find that current models either fail on specific STEM subjects and spatial-geometric knowledge points or break down on fine-grained visual perception and complex response formats (such as line matching, symbol reading, and multi-step verification), motivating future work on curriculum-targeted STEM reasoning and spatially grounded multimodal perception. Evaluation code, aggregate data, and experimental records are available at \mbox{\fontsize{8}{9.5}\selectfont\href{https://anonymous.4open.science/r/EduGrade-All-EC51/}{https://anonymous.4open.science/r/EduGrade-All-EC51/}.}\looseness=-1\relax
\end{abstract}

\begin{table*}[t]
\centering\footnotesize
\setlength{\tabcolsep}{1.4pt}
\renewcommand{\arraystretch}{0.96}
\newcommand{\hasfeature}{\textcolor[HTML]{00A651}{\normalsize\ding{52}}}
\newcommand{\nofeature}{\textcolor{black}{\normalsize\ding{56}}}
\begin{tabular*}{\linewidth}{@{\extracolsep{\fill}}lcccccc@{}}
\toprule
Feature & \href{https://huggingface.co/datasets/AI4Math/MathVista}{\textcolor{black}{MathVista}} & \href{https://huggingface.co/datasets/allenai/DrawEduMath}{\textcolor{black}{DrawEduMath}} & \href{https://github.com/yuhangsu82/SketchJudge}{\textcolor{black}{SketchJudge}} & \href{https://aclanthology.org/2026.emnlp-main.2417.pdf}{\textcolor{black}{HG-Bench}} & \href{https://aclanthology.org/2026.findings-acl.466/}{\textcolor{black}{EduMARS}} & \textbf{EduGrade-All}\\
\midrule
Scale (native units) & 6,141 & 2,030 & 1,015 & 500 & $>4{,}500$ & 28,911\\
Multi-subject K--12 coverage & \nofeature & \nofeature & \nofeature & \hasfeature & \hasfeature & \hasfeature\\
Four-level knowledge taxonomy & \nofeature & \nofeature & \nofeature & \nofeature & \nofeature & \hasfeature\\
Human handwriting or drawing & \nofeature & \hasfeature & \hasfeature & \hasfeature & \hasfeature & \hasfeature\\
Problem \& work in one crop + OCR & \nofeature & \nofeature & \nofeature & \nofeature & \nofeature & \hasfeature\\
Grades student work & \nofeature & \nofeature & \hasfeature & \nofeature & \hasfeature & \hasfeature\\
Binary verdict per slot \& IAR & \nofeature & \nofeature & \nofeature & \nofeature & \nofeature & \hasfeature\\
Image access & Public & Public & Public & Restricted & Gated & Controlled\\
\bottomrule
\end{tabular*}
\caption{\textbf{Comparison of multimodal educational benchmarks.} Counts refer to questions \citep{lu2024mathvista}, student images \citep{baral2025drawedumath}, diagrams \citep{su2026sketchjudge}, homework samples \citep{zhao2026hg}, responses \citep{zhao2026edumars}, and exercises (EduGrade-All, totaling 96,555 answer slots).}
\label{tab:positioning}
\end{table*}

\section{Introduction}\label{sec:intro}
Multimodal Large Language Models (MLLMs) \citep{liu2023llava,openai2024gpt4o,gemini2025gemini25,bai2025qwen3vl} have demonstrated strong performance across diverse visual understanding and academic reasoning tasks---including document comprehension \citep{mathew2021docvqa}, chart interpretation \citep{masry2022chartqa}, visual mathematical reasoning \citep{lu2024mathvista,zhang2024mathverse}, and multi-discipline or Olympiad-level scientific problem solving \citep{yue2024mmmu,he2024olympiadbench}---fueling rapid deployment in real-world education such as automated schoolwork grading \citep{baral2025drawedumath,zhao2026hg,zhao2026edumars}. Grading authentic homework adds demands beyond solving textbook problems \citep{lu2024mathvista}. A grader must perceive messy handwriting and hand-drawn sketches in situ, ground each student attempt to its exact answer region, solve the underlying problem, verify correctness, and apply the underlying curriculum concepts.

Despite growing interest, current MLLMs have not been thoroughly diagnosed on authentic grading, and educators still lack a clear answer to a vital question: \emph{across which K--12 subjects, grade levels, and knowledge points can mainstream MLLMs actually grade real student work reliably?} Existing benchmarks fall short in three respects (Table~\ref{tab:positioning}). First, problem-solving suites omit student work \citep{lu2024mathvista,wang2024mathvision}, while drawing benchmarks focus on narrow domains \citep{baral2025drawedumath,su2026sketchjudge}. Second, localizing answers \citep{zhao2026hg} or scoring responses against rubrics \citep{zhao2026edumars} leaves open which individual answers a grader misjudges. Third, existing benchmarks lack full-curriculum textbook coverage and report aggregate scores that hide variation across knowledge points.

To bridge this gap, we introduce \textbf{EduGrade-All}, a multimodal grading benchmark built from authentic student homework. Crucially, EduGrade-All is anchored in a four-level knowledge taxonomy compiled by expert teachers from 340 K--12 textbooks spanning the full pre-university curriculum---from primary school through pre-\emph{Gaokao} senior high---with real student exercises systematically annotated across textbook knowledge points so that the breadth of pre-university coursework is represented. EduGrade-All preserves explicit links across three pedagogical units: the \emph{answer slot} (one binary decision), the \emph{question} (one complete exercise), and the \emph{knowledge point} (a textbook concept shared across formats). In addition, every exercise and answer slot is annotated with fine-grained prompt-demand and student-response types---such as multiple-choice, fill-in-the-blank, calculation, proof, drawing, and line-matching formats (36 question types and 168 observed response tags)---ensuring that diverse classroom task types are thoroughly represented. We define a 24,831-question \emph{Main Cohort} and a 2,000-question subset for lightweight evaluation (\textbf{Pub-2K}, Figure~\ref{fig:pub}).

\begin{figure*}[t]
\centering
\includegraphics[width=0.90\linewidth]{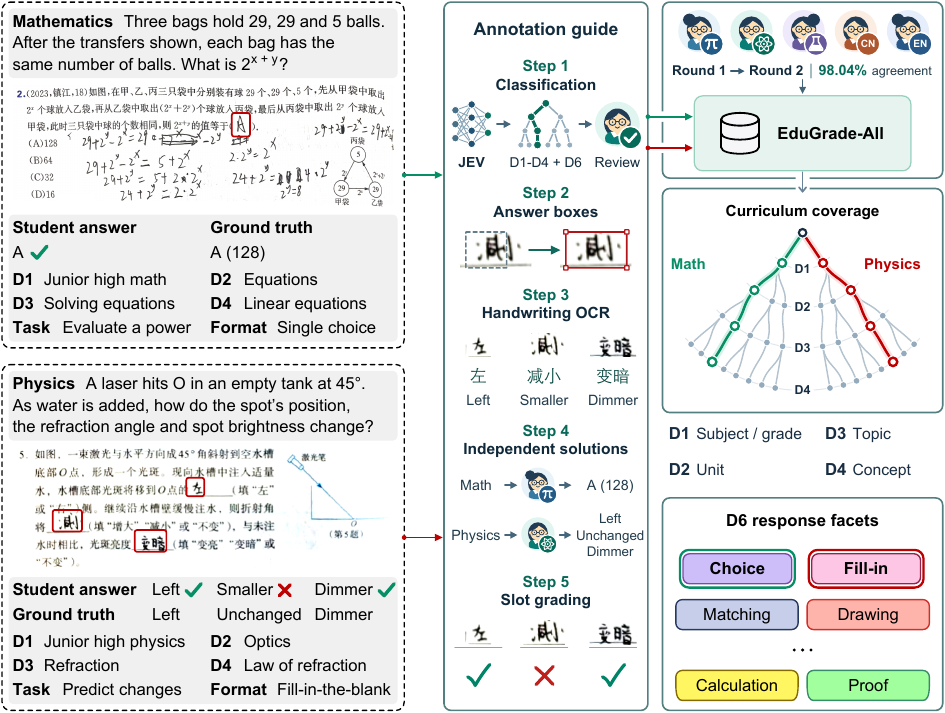}
\caption{\textbf{How EduGrade-All links authentic student work to the K--12 curriculum.} Left: annotated math (single-choice) and physics (three-blank) crops with red answer boxes, verdicts, and D1--D4 / task-format tags. Right: five-step annotation workflow, curriculum coverage across 1,224 concepts, D6 response facets, and 98.04\% sequential review agreement.}
\label{fig:agent}
\end{figure*}

Grounded in this full pre-university curriculum, we conduct an educational ``health check'' across 24 proprietary and open-weight MLLMs. Specifically, we decompose grading failures across 15 fine-grained diagnostic dimensions (spanning visual perception, task reading, reasoning, and output formatting) alongside seven response-demand facets to pinpoint where mainstream models break down; in parallel, analyzing accuracy at knowledge-point granularity across the K--12 taxonomy localizes the exact textbook concepts where models consistently underperform, offering actionable insights for curriculum-targeted STEM post-training and spatially grounded visual perception. Our main contributions are threefold:
\begin{itemize}\setlength{\itemsep}{2pt}\setlength{\parsep}{0pt}
\item \textbf{Curriculum-Complete Authentic Benchmark.} We introduce \textbf{EduGrade-All} and its compact subset \textbf{Pub-2K}, anchored in an expert-compiled primary-to-pre-university textbook taxonomy with rich question-demand and response-format annotations.
\item \textbf{Curriculum-Wide Educational Health Check.} We evaluate 17 models on Main (696 concepts) and 7 additional models on Pub-2K (92 concepts with $\ge 30$ questions) across eight K--12 subject groups, exposing systemic spatial-geometric, STEM, and multi-slot grading blind spots.
\item \textbf{Multi-Facet and Error-Type Failure Diagnosis.} Combining a 7-facet response-demand analysis with a 15-dimension failure taxonomy, we uncover distinct family error signatures and asymmetric scaling where high-level reading improves with model size while fine-grained symbol perception stalls.
\end{itemize}

\section{The EduGrade-All Benchmark}\label{sec:benchmark}
Table~\ref{tab:positioning} positions EduGrade-All against prior multimodal educational and grading benchmarks: MathVista \citep{lu2024mathvista}, DrawEduMath \citep{baral2025drawedumath}, SketchJudge \citep{su2026sketchjudge}, HG-Bench \citep{zhao2026hg}, and EduMARS \citep{zhao2026edumars}. EduGrade-All uniquely unifies large-scale authentic K--12 homework across all major school subjects, a four-level textbook knowledge taxonomy, unified problem-and-work crops with OCR, and slot-level binary verdicts with Incorrect-Answer Recall (IAR).

\subsection{Authentic Multi-Slot Composition}\label{sec:data_comp}
EduGrade-All links 96,555 human-verified binary judgments to 28,911 authentic exercises from 8,378 photographed K--12 homework pages. Each crop pairs the printed stem with handwritten or drawn student work, OCR text, and answer-region bounding boxes (Figure~\ref{fig:agent}). Over half of all exercises contain multiple coupled slots---such as the three-blank optics problem in Figure~\ref{fig:agent}---spanning 36 question types, eight school subject groups, and all three pre-university grade bands from Primary (Grades~1--6) through Junior High (7--9) to Senior High (10--12; full breakdown in Appendix Table~\ref{tab:stats_full}).

\subsection{Full-Curriculum Textbook Taxonomy (D1--D4) and Response Facets (D6)}\label{sec:taxonomy}
A defining strength of EduGrade-All is its alignment with the complete pre-university curriculum. Expert teachers and curriculum specialists compiled 340 K--12 textbooks---spanning everything students learn from primary school through pre-\emph{Gaokao} senior high---into a four-level knowledge graph of 7,293 curriculum nodes linking \textbf{D1} subject/grade contexts, \textbf{D2} units, \textbf{D3} topics, and \textbf{D4} atomic textbook concepts. Authentic homework was systematically mapped onto this ontology (Figure~\ref{fig:agent}), populating 23/24 D1 contexts, 182 D2 units, 1,392 D3 topics, and 1,224 D4 concepts, including 696 well-populated concepts ($\ge 30$ exercises; Appendix Table~\ref{tab:facet}). Tags are assigned by a high-accuracy multi-label classifier ($>98\%$ micro-F1; 93.68\% D3--D2 graph consistency; Appendix~\ref{app:tags}). Orthogonal \textbf{D6} response facets (168 of 191 tags observed in the Archive, spanning response format, task demand, required action, answer layout, answer content, stem cues, and grading requirements) further capture how each question is posed and answered independently of curriculum topic.

\subsection{Human Verification and Evaluation Splits}\label{sec:splits}
Every slot is scored against the human-verified judgment of the student's actual answer, achieving 98.04\% sequential review agreement ($\kappa = 0.919$) across 30,385 paired Main slots (Appendix Table~\ref{tab:reviewrates}). Excluding essays, listening/audio items, and untagged exercises yields the \textbf{Main Cohort} (24,831 exercises, 83,081 slots, 1,217 D4 concepts). For lightweight frontier evaluation, \textbf{Pub-2K} uniformly samples 2,000 exercises (6,745 slots, 935 D4 concepts) matching Main distributions (Appendix Table~\ref{tab:stats_full}).

\section{Diagnostic Evaluation Setup}\label{sec:protocol}
\paragraph{Three-unit diagnostic metrics.}
A single accuracy number obscures how an educational grader succeeds or fails in practice. Because real students answer most slots correctly and many worksheets contain multiple interdependent blanks, we score explicit binary verdicts while co-reporting verdict coverage across six complementary ``vital signs'' spanning answer slots, whole questions, and textbook concepts. At the slot level, \textbf{Slot} measures exact accuracy over judged binary verdicts, \textbf{IAR} (Incorrect-Answer Recall) measures the fraction of judged incorrect student answers correctly flagged---directly capturing error sensitivity against false-acceptance bias---and \textbf{BA} averages IAR with correct-answer recall to balance both classes. At the exercise level, \textbf{Case} grants credit only when \emph{every} eligible slot on a fully graded question is judged correctly, reflecting how often a teacher can return an exercise without manual correction. At the curriculum level, \textbf{D4 Macro} averages Slot equally across all 696 well-populated concepts ($\ge 30$ exercises) to prevent high-frequency drills from masking narrow gaps, while \textbf{Tail-70} averages each model's 70 weakest concepts (bottom decile) to quantify worst-case curriculum risk. Finally, \textbf{Miss} tracks the share of slots lacking a recoverable binary verdict due to abstentions, refusals, or malformed outputs.

\begin{figure}[!t]
    \centering
    \includegraphics[width=0.88\linewidth]{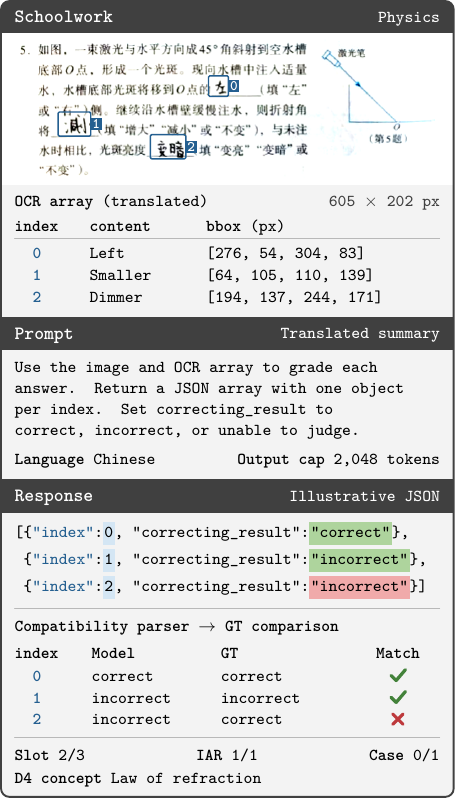}
    \caption{\textbf{Unified grading prompt and diagnostic evaluation pipeline.}
    Each grader receives a schoolwork image, a zero-indexed OCR array
    with pixel-level bounding boxes, and a unified Chinese grading
    prompt.}
    \label{fig:eval_pipeline}
\end{figure}

\begin{table*}[t]\centering\scriptsize
\setlength{\tabcolsep}{0pt}
\newcommand{\metriccell}[1]{\makebox[.094\linewidth][c]{#1}}
\renewcommand{\arraystretch}{0.90}\addtolength{\belowrulesep}{-0.44pt}
\newcommand{\modelbadge}[2]{\smash{\raisebox{-1.21pt}{\includegraphics[page=#1,width=7.9pt]{Table2-Marks-V7.pdf}}}\hspace{2.6pt}\textbf{#2}}
\newcommand{\rankshade}[2]{\smash{\makebox[2.25em][c]{\makebox[0pt][c]{\raisebox{-1.405pt}{\includegraphics[page=#1,width=25.4pt,height=7.97pt]{Table2-Marks-V7.pdf}}}\makebox[0pt][c]{#2}}}}
\newcommand{\rankbest}[1]{\rankshade{9}{\textbf{#1}}}
\newcommand{\ranksecond}[1]{\rankshade{10}{#1}}
\begin{tabular*}{\linewidth}{@{\extracolsep{\fill}}lcccccccc@{}}\toprule
&\multicolumn{3}{c}{Pub-2K (2,000 Q / 6,745 slots)}&\multicolumn{5}{c}{Main Cohort (24,831 Q / 83,081 slots)}\\
\cmidrule(lr){2-4}\cmidrule(l){5-9}
Grader & Slot & Case & IAR & Slot & Case & IAR & D4 & Tail-70\\\midrule
\emph{Always-Accept Baseline} & 85.99 & 69.70 & 0.00 & 86.14 & 70.90 & 0.00 & 81.40 & 69.29\\
\midrule
\multicolumn{9}{@{}l}{\emph{Chinese models, both cohorts (17 graders)}}\\[1.65pt]
\modelbadge{1}{Qwen3.8 Max} & \metriccell{\rankbest{91.96}} & \metriccell{\rankbest{80.98}} & \metriccell{\rankbest{71.74}} & \metriccell{\rankbest{91.30}} & \metriccell{\rankbest{80.15}} & \metriccell{\ranksecond{69.71}} & \metriccell{\rankbest{89.87}} & \metriccell{\rankbest{81.72}}\\
\modelbadge{1}{Qwen4 Max} & \metriccell{\ranksecond{90.56}} & \metriccell{\ranksecond{78.28}} & \metriccell{68.53} & \metriccell{\ranksecond{90.24}} & \metriccell{\ranksecond{77.61}} & \metriccell{67.97} & \metriccell{\ranksecond{88.56}} & \metriccell{\ranksecond{80.31}}\\
\modelbadge{2}{Kimi K3} & \metriccell{88.71} & \metriccell{72.95} & \metriccell{\ranksecond{70.85}} & \metriccell{88.22} & \metriccell{74.17} & \metriccell{\rankbest{70.21}} & \metriccell{85.41} & \metriccell{73.02}\\
\modelbadge{1}{Qwen3.7 Flash} & \metriccell{86.54} & \metriccell{73.40} & \metriccell{56.41} & \metriccell{86.23} & \metriccell{72.60} & \metriccell{56.05} & \metriccell{83.62} & \metriccell{72.25}\\
\modelbadge{1}{Qwen3.8 Flash} & \metriccell{85.98} & \metriccell{66.25} & \metriccell{49.61} & \metriccell{85.73} & \metriccell{66.58} & \metriccell{48.31} & \metriccell{83.12} & \metriccell{73.79}\\
\modelbadge{1}{Qwen3.5-397B-A17B} & \metriccell{85.72} & \metriccell{65.89} & \metriccell{52.46} & \metriccell{85.43} & \metriccell{66.24} & \metriccell{51.63} & \metriccell{82.59} & \metriccell{73.07}\\
\modelbadge{1}{Qwen3.6-27B} & \metriccell{84.84} & \metriccell{64.52} & \metriccell{57.53} & \metriccell{84.93} & \metriccell{65.99} & \metriccell{56.79} & \metriccell{82.38} & \metriccell{72.74}\\
\modelbadge{1}{Qwen2.5-VL-72B} & \metriccell{84.37} & \metriccell{67.09} & \metriccell{46.15} & \metriccell{84.38} & \metriccell{67.25} & \metriccell{44.10} & \metriccell{80.69} & \metriccell{69.76}\\
\modelbadge{3}{DeepSeek Flash 1214} & \metriccell{84.01} & \metriccell{65.77} & \metriccell{69.15} & \metriccell{83.48} & \metriccell{66.70} & \metriccell{69.12} & \metriccell{80.02} & \metriccell{63.58}\\
\modelbadge{3}{DeepSeek Flash 1017} & \metriccell{83.33} & \metriccell{63.28} & \metriccell{63.31} & \metriccell{82.97} & \metriccell{64.50} & \metriccell{59.08} & \metriccell{79.52} & \metriccell{63.23}\\
\modelbadge{1}{Qwen3.5-35B-A3B} & \metriccell{82.87} & \metriccell{61.09} & \metriccell{51.00} & \metriccell{82.41} & \metriccell{60.58} & \metriccell{50.46} & \metriccell{79.02} & \metriccell{68.79}\\
\modelbadge{1}{Qwen3-VL-32B} & \metriccell{81.71} & \metriccell{61.39} & \metriccell{59.10} & \metriccell{80.49} & \metriccell{61.10} & \metriccell{55.82} & \metriccell{76.02} & \metriccell{62.52}\\
\modelbadge{1}{Qwen3-VL-30B-A3B} & \metriccell{76.29} & \metriccell{50.56} & \metriccell{42.65} & \metriccell{76.37} & \metriccell{49.56} & \metriccell{43.91} & \metriccell{73.50} & \metriccell{57.37}\\
\modelbadge{1}{Qwen3-VL-8B} & \metriccell{75.21} & \metriccell{57.71} & \metriccell{51.78} & \metriccell{74.03} & \metriccell{57.83} & \metriccell{50.76} & \metriccell{72.01} & \metriccell{59.03}\\
\modelbadge{4}{InternVL3.5-8B} & \metriccell{69.86} & \metriccell{48.92} & \metriccell{49.14} & \metriccell{70.37} & \metriccell{51.56} & \metriccell{48.69} & \metriccell{67.41} & \metriccell{52.40}\\
\modelbadge{1}{Qwen3-VL-2B} & \metriccell{67.80} & \metriccell{50.77} & \metriccell{45.33} & \metriccell{66.35} & \metriccell{49.09} & \metriccell{46.90} & \metriccell{60.33} & \metriccell{46.64}\\
\modelbadge{4}{InternVL3.5-4B} & \metriccell{67.22} & \metriccell{45.71} & \metriccell{52.57} & \metriccell{66.23} & \metriccell{46.56} & \metriccell{51.11} & \metriccell{65.37} & \metriccell{51.29}\\
\midrule
\multicolumn{4}{@{}l}{\emph{International models, Pub-2K only (7 graders)}}&\multicolumn{5}{c}{\emph{Pub-2K coverage and error counts}}\\
Grader & Slot & Case & IAR & Judged & Complete & \makebox[0pt]{Errors judged} & Found & Accept\\\midrule
\modelbadge{5}{Claude Opus 5.5} & \metriccell{\rankbest{94.00}} & \metriccell{\rankbest{85.09}} & \metriccell{80.09} & \metriccell{6,683} & \metriccell{1,972} & \metriccell{919} & \metriccell{736} & \metriccell{86.25}\\
\modelbadge{6}{GPT-6.3 Astra} & \metriccell{\ranksecond{93.87}} & \metriccell{\ranksecond{84.94}} & \metriccell{80.69} & \metriccell{6,628} & \metriccell{1,959} & \metriccell{922} & \metriccell{744} & \metriccell{86.09}\\
\modelbadge{6}{GPT-6.2 Sol} & \metriccell{93.45} & \metriccell{84.00} & \metriccell{82.97} & \metriccell{6,640} & \metriccell{1,963} & \metriccell{928} & \metriccell{770} & \metriccell{86.02}\\
\modelbadge{7}{Gemini 3.8 Flash} & \metriccell{92.85} & \metriccell{84.88} & \metriccell{\ranksecond{84.31}} & \metriccell{6,362} & \metriccell{1,931} & \metriccell{886} & \metriccell{747} & \metriccell{86.07}\\
\modelbadge{7}{Gemini 4 Carbon} & \metriccell{92.48} & \metriccell{83.85} & \metriccell{\rankbest{87.41}} & \metriccell{5,677} & \metriccell{1,839} & \metriccell{802} & \metriccell{701} & \metriccell{85.87}\\
\modelbadge{5}{Claude Haiku 5.5} & \metriccell{91.59} & \metriccell{80.98} & \metriccell{65.58} & \metriccell{5,978} & \metriccell{1,809} & \metriccell{796} & \metriccell{522} & \metriccell{86.68}\\
\modelbadge{8}{Grok 4.1 Fast Reasoning} & \metriccell{87.31} & \metriccell{73.89} & \metriccell{71.65} & \metriccell{6,440} & \metriccell{1,900} & \metriccell{903} & \metriccell{647} & \metriccell{85.98}\\
\bottomrule\end{tabular*}
\caption{\textbf{Main educational health check leaderboard (\%).} Darker and lighter blue mark first and second place within each group, cohort and metric. D4 averages 696 concepts ($\ge 30$ Q). Tail-70 averages each grader's 70 weakest concepts. The last five columns in the bottom block report coverage, error counts and always-accept accuracy. See Appendix Tables~\ref{tab:pubden} and~\ref{tab:cohort}.}
\label{tab:full}
\end{table*}

\paragraph{Evaluated models and unified protocol.}
We benchmark 24 mainstream MLLMs spanning proprietary flagships and open-weight models from 2B to 397B MoE across eight major model families---Qwen \citep{bai2025qwen3vl}, InternVL \citep{wang2025internvl35}, Kimi \citep{kimi2025kimivl}, DeepSeek \citep{wu2024deepseekvl2}, GPT \citep{openai2024gpt4o}, Claude \citep{anthropic2025claude4}, Gemini \citep{gemini2025gemini25}, and Grok \citep{xai2025grok3}: 17 graders on both Main and Pub-2K plus 7 additional frontier graders on Pub-2K. As illustrated in Figure~\ref{fig:eval_pipeline}, every model receives the identical question crop, pixel-indexed OCR array, and Chinese grading instruction under a 2,048-token output cap (Appendix~\ref{app:prompt_template}, Appendix Table~\ref{tab:runsettings}). Because multi-slot JSON grading is sensitive to extraction and formatting conventions \citep{zheng2024robust,molfese2025right,hasan2026same}, we archive raw outputs and score every run with a standardized compatibility JSON parser that strips Markdown fences and recovers valid indexed verdicts while co-reporting missing rates (Appendix~\ref{app:parsing_stats}).

\section{Educational Health Check of Mainstream MLLMs}\label{sec:healthcheck}

\subsection{Overall Profile: Error Blindness and Multi-Slot Collapse}\label{sec:overall}
Table~\ref{tab:full} and Figure~\ref{fig:pub} show that aggregate slot accuracy substantially overstates real classroom readiness. Because students answer approximately 86\% of slots correctly, a trivial \emph{always-accept} baseline beats most evaluated MLLMs on Slot accuracy: only 4 of 17 models surpass it on Main and 11 of 24 on Pub-2K---indicating that the majority of current models still make more net grading errors than a degenerate baseline that never inspects student work, largely because false rejections of correct answers outweigh genuine mistake detections.

\begin{figure*}[t]
\centering
\includegraphics[width=0.91\textwidth]{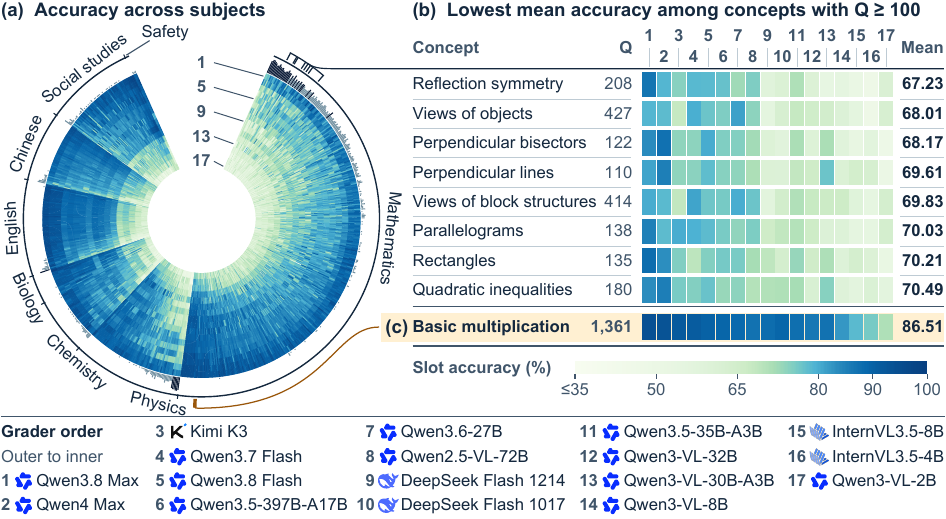}
\caption{\textbf{Slot accuracy on 24,830 shared exercises across 696 curriculum concepts.} (a)~From outer to inner, rings rank 17 graders by decreasing D4 Macro accuracy, weighting all concepts equally. Darker blue indicates higher accuracy. Within each subject, mean accuracy increases clockwise. Outer bars count graders placing a concept in their bottom decile, including ties (dark for $\geq 9$ graders). (b)~Of the eight lowest-scoring concepts with at least 100 exercises, seven involve geometry or spatial reasoning. (c)~Mean accuracy reaches 86.51\% on basic multiplication.}
\label{fig:types57}
\end{figure*}

High Slot accuracy further masks two severe operational failures. First, \textbf{error blindness is pervasive}: even top frontier Pub-2K graders (Claude Opus~5.5, GPT-6.3 Astra) miss roughly one fifth of judged student errors, while the leading Main grader (Qwen3.8 Max) misses nearly a third (69.71\% IAR; Appendix Table~\ref{tab:cohort}). Over a quarter of paired Main comparisons (original 15 models, excluding the two added DeepSeek Flash snapshots) reverse rank between Slot and IAR (28/105, Appendix~\ref{app:stress58}), and high conditional IAR can mask lower verdict coverage (e.g., Gemini 4 Carbon vs.\ GPT-6.2 Sol on Pub-2K). Second, \textbf{multi-slot homework compounds errors sharply}: as Figure~\ref{fig:pub} shows, whole-exercise Case accuracy trails per-answer Slot accuracy by 8--26 points, plunging to just 43.25\% on exercises with six or more slots despite 84.32\% per-slot accuracy\allowbreak---so over half of those exercises still contain at least one grading error.

\subsection{Curriculum-Wide Knowledge-Point Diagnosis}\label{sec:knowledge_points}
Anchored in our 340-textbook primary-to-pre-\emph{Gaokao} ontology, Figure~\ref{fig:types57} maps model competence across all 696 well-populated curriculum concepts---defined as D4 textbook concepts represented by at least 30 authentic exercises in Main to ensure stable per-concept estimates (with the lowest-concept comparison in Panel~b further restricted to the 338 concepts containing at least 100 exercises).

\paragraph{Universal spatial-geometric blind spots versus procedural mastery.}
Figure~\ref{fig:types57}(a)--(c) exposes a stark curriculum divide. While MLLMs reliably grade routine procedural skills like \emph{basic multiplication} (Figure~\ref{fig:types57}c), dense clusters of dark outer bars in Figure~\ref{fig:types57}(a) show that models across families fail on the same concepts. Among high-support concepts ($\ge 100$ Q; Figure~\ref{fig:types57}b), seven of the eight weakest involve geometry or 2D/3D spatial reasoning---led by \emph{reflection symmetry} (where all 17 Main graders score below their overall average), \emph{views of objects}, and \emph{perpendicular bisectors}. Echoing visual-spatial shortcomings observed in MLLMs \citep{fu2024blink,chen2024spatialvlm,tong2024eyes}, cross-model correlations over the 696 concepts are strongly positive across distinct families (median $r=0.71$ among the top-10 models; Appendix Table~\ref{tab:d4_corr}), confirming systemic architectural blind spots rather than isolated model quirks.

\begin{figure*}[t]
\centering
\includegraphics[width=0.86\textwidth]{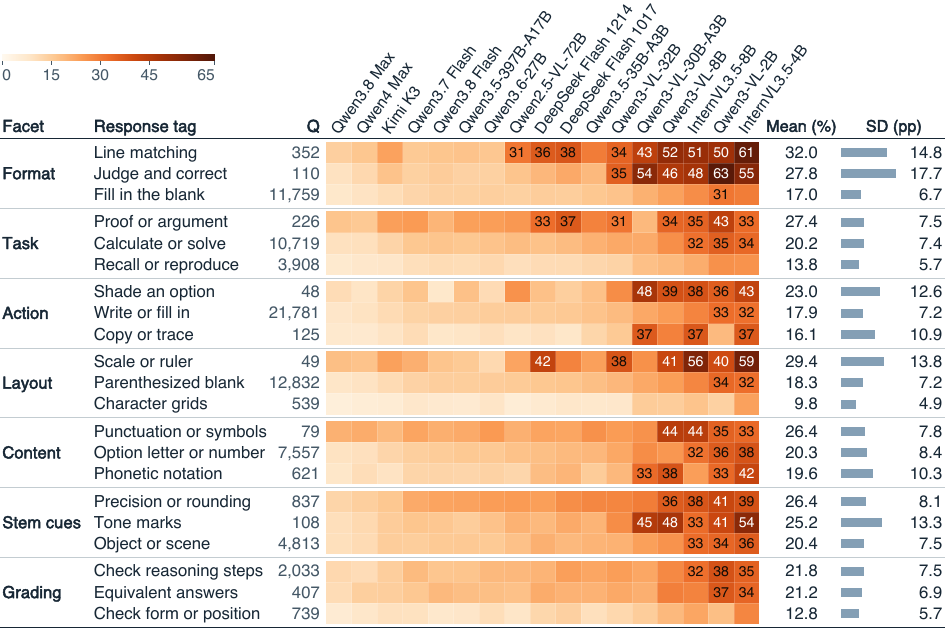}
\caption{\textbf{Slot error rates across 21 D6 response tags spanning seven facets on Main.} Darker cells denote higher error rates among valid binary decisions (rates $\ge 30\%$ printed). On average, graders err substantially more on spatially grounded and verification-heavy formats (e.g., line matching, scale/ruler reading, judge-and-correct, proof) than on routine text fill-ins or character grids.}
\label{fig:d6-response-tags}
\end{figure*}

\paragraph{Subject gaps, long-tail risk, and pre-university grade progression.}
Across the eight school subject groups (Appendix Table~\ref{tab:subject_breakdown}), average Slot accuracy is highest in \textbf{Chinese} (85.07\%) and lowest in STEM subjects led by \textbf{Chemistry} (78.50\%) and \textbf{Mathematics} (78.96\%), whereas error detection (IAR) peaks in \textbf{English} yet lags sharply in \textbf{Biology} and \textbf{Chinese}. Across every model, worst-decile concepts (Tail-70) lag macro accuracy substantially and persist strongly on unseen pages (6.47 pp across five folds). Finally, performance degrades \textbf{strictly monotonically from Primary (Grades~1--6) through Junior High (7--9) to Senior High (10--12) across all 17 Main graders} (Appendix Table~\ref{tab:extended}), with open-weight models losing over twice as much accuracy as proprietary flagships on pre-\emph{Gaokao} senior-high work.

\subsection{Question-Type and Response-Format Bottlenecks}\label{sec:multidim}
Whereas Section~\ref{sec:knowledge_points} diagnoses competence by textbook knowledge point, different question formulations impose markedly different demands on how a student must express an answer. Here we shift focus from curriculum concepts to \emph{question and student-response types}, examining how grading accuracy varies across task formats and model families. Figure~\ref{fig:d6-response-tags} visualizes slot error rates across 21 representative D6 response tags spanning all seven response facets on Main (151 tags with $\ge 30$ questions appear in Appendix~\ref{app:d6_catalog}).

Three clear cross-facet bottlenecks emerge across question types. First, \textbf{spatially grounded formats and layouts trigger the highest error rates}: \emph{line matching} nearly doubles the average error rate of \emph{fill-in-the-blank} (32.0\% vs.\ 17.0\%, worse on every single grader; qualitative worksheet cases in Appendix~\ref{app:error_cases}), while \emph{scale/ruler reading} and \emph{option shading} sharply trail structured text layouts like \emph{character grids} in accuracy. This is consistent with recent research demonstrating that current vision--language models still struggle with visual perception tightly coupled with text, geometric layout, and diagram structure \citep{zhang2024mathverse,fu2024blink,tong2024eyes}. Second, \textbf{critical verification and multi-step demands expose deep reasoning limits}: \emph{judge and correct}, \emph{proof or argument}, and \emph{checking reasoning steps} consistently fail far more often than simple \emph{recall}, underscoring the persistent gap between generating plausible answers and rigorously auditing intermediate logic or diagnosing subtle student mistakes \citep{lightman2024verify,he2024olympiadbench,zheng2025processbench}. Third, \textbf{micro-level symbolic cues}---including \emph{punctuation/symbols}, \emph{precision/rounding}, and \emph{tone marks}---consistently trip up both open-weight and mid-tier proprietary graders, revealing a shared vulnerability in fine-grained visual perception that echoes recent atomic perception benchmarks targeting small symbols, marks, and high-resolution local details \citep{wu2024vstar,wang2025hrbench,lin2026perceptionbench}.

\begin{figure*}[t]
\centering
\includegraphics[width=0.86\textwidth]{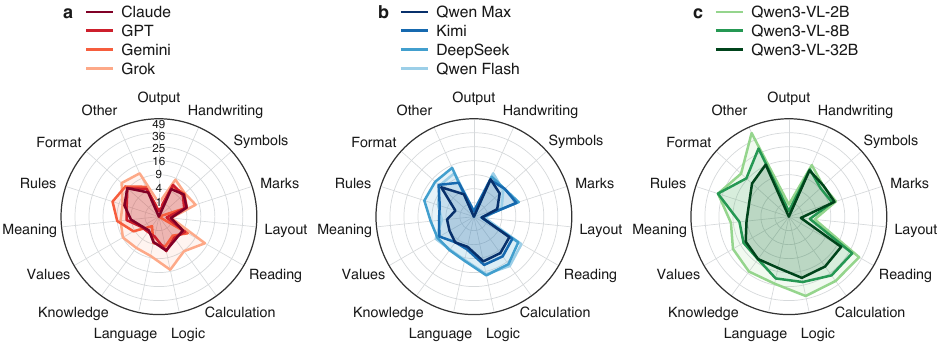}
\caption{\textbf{Fine-grained grading error profiles per 1,000 valid binary verdicts on Pub-2K across 15 diagnostic axes (square-root scale).} Panels (a) and (b) contrast proprietary and open-source model families, revealing distinct failure signatures across reading, reasoning, perception, and formatting. Panel (c) tracks Qwen3-VL scaling (2B$\to$8B$\to$32B): task interpretation errors (\emph{Reading}) drop sharply (33.6$\to$27.4$\to$18.7), whereas fine-grained digit and mathematical symbol errors (\emph{Symbols}) show no consistent reduction (10.9, 9.3, 11.0).}
\label{fig:pub2k-error-profiles}
\end{figure*}

\subsection{Fine-Grained Error Taxonomy and Asymmetric Scaling}\label{sec:scaling}
To uncover \emph{why} graders fail on individual exercises, Figure~\ref{fig:pub2k-error-profiles} decomposes errors per 1,000 valid binary verdicts on Pub-2K across 15 diagnostic axes spanning perception (\emph{Handwriting}, \emph{Symbols}, \emph{Marks}, \emph{Layout}), comprehension and reasoning (\emph{Reading}, \emph{Calculation}, \emph{Logic}, \emph{Language}, \emph{Knowledge}, \emph{Values}, \emph{Meaning}, \emph{Rules}), formatting (\emph{Format}, \emph{Output}), and other grading decisions (\emph{Other}) (Appendix~\ref{app:error_attribution}).

Panels (a) and (b) reveal \textbf{divergent failure signatures across model families}. Among proprietary frontier models (Figure~\ref{fig:pub2k-error-profiles}a), Claude and GPT keep the tightest error envelopes---Claude stays compact on core reasoning with localized sensitivity in \emph{Format} and \emph{Marks}, while GPT and Gemini retain persistent lobes on \emph{Reading}, \emph{Logic}, \emph{Symbols}, and \emph{Marks}---and Grok expands broadly across reasoning and comprehension axes (\emph{Reading}, \emph{Calculation}, \emph{Logic}, \emph{Knowledge}). Across leading open-source model families (Figure~\ref{fig:pub2k-error-profiles}b), Qwen Max achieves the smallest envelope, whereas DeepSeek and Qwen Flash spike prominently across \emph{Reading}, \emph{Logic}, \emph{Knowledge}, and visual \emph{Marks}.

Most strikingly, Panel (c) exposes \textbf{asymmetric scaling} within Qwen3-VL (2B$\to$8B$\to$32B): parameter scaling steadily reduces high-level task-interpretation errors (\emph{Reading}: 33.6$\to$27.4$\to$18.7) and shrinks \emph{Logic} and \emph{Knowledge} errors, yet fine-grained perceptual errors on digits and mathematical notation (\emph{Symbols}: 10.9, 9.3, 11.0) fail to decline with scale. Across generations, larger models can also trade error recall for conservative acceptance---Qwen2.5-VL-72B beats Qwen3-VL-32B on Slot solely by rejecting fewer correct answers while trailing sharply on IAR (Appendix Table~\ref{tab:pairs}). Scaling language backbones alone therefore cannot resolve fine-grained visual perception and verification bottlenecks in authentic schoolwork grading; closing this gap will require dedicated vision-centric supervision on handwritten symbols, spatial layouts, and error-sensitive step verification.

\section{Related Work}\label{sec:related}
\paragraph{Multimodal reasoning and educational grading benchmarks.}
Classic automated grading focused on text-only essays and short answers \citep{burrows2015eras,taghipour2016neural}, while educational modeling emphasized knowledge-point mastery tracking \citep{piech2015dkt}. Recent text and multimodal benchmarks evaluate clean problem solving across science diagrams, math, and multi-discipline exams---including AI2D \citep{kembhavi2016ai2d}, GeoQA \citep{chen2021geoqa}, ScienceQA \citep{lu2022scienceqa}, GSM8K \citep{cobbe2021gsm8k}, MATH \citep{hendrycks2021math}, MathVista \citep{lu2024mathvista}, MathVerse \citep{zhang2024mathverse}, MATH-Vision \citep{wang2024mathvision}, MMMU \citep{yue2024mmmu}, OlympiadBench \citep{he2024olympiadbench}, MMBench \citep{liu2024mmbench}, MMStar \citep{chen2024mmstar}, and OCRBench \citep{liu2024ocrbench}---while verification suites audit step-level text errors \citep{lightman2024verify,zheng2025processbench}. Closer to our setting, DrawEduMath \citep{baral2025drawedumath}, HG-Bench \citep{zhao2026hg}, SketchJudge \citep{su2026sketchjudge}, and EduMARS \citep{zhao2026edumars} evaluate authentic student handwriting, grounding, diagrams, or holistic rubrics. EduGrade-All uniquely unifies 28,911 authentic student exercises, slot-level IAR/Case evaluation, 168 observed response tags, and an expert-compiled primary-to-pre-university textbook taxonomy.

\paragraph{Fine-grained perception bottlenecks and LLM-as-a-Judge reliability.}
A growing body of work demonstrates that MLLMs suffer persistent blind spots in visual-spatial reasoning and atomic fine-grained perception---spanning BLINK \citep{fu2024blink}, SpatialVLM \citep{chen2024spatialvlm}, MMVP \citep{tong2024eyes}, V$^*$ \citep{wu2024vstar}, HR-Bench \citep{wang2025hrbench}, and PerceptionBench \citep{lin2026perceptionbench}. Parallel studies highlight systematic biases in LLM-as-a-Judge scoring \citep{zheng2023judging} and leaderboard sensitivity to output parsing and prompt formatting \citep{zheng2024robust,molfese2025right,hasan2026same}. EduGrade-All bridges these lines by quantifying how perceptual, reasoning, and formatting bottlenecks manifest simultaneously on authentic K--12 student work.

\section{Conclusion}\label{sec:conclusion}
We presented \textbf{EduGrade-All}, a large-scale K--12 grading benchmark of 28,911 authentic student exercises (96,555 answer slots) anchored in an expert-compiled four-level textbook taxonomy spanning primary school through pre-\emph{Gaokao} senior high. Our educational health check of 24 mainstream MLLMs exposes systemic STEM and spatial-geometric blind spots, severe question-format and multi-slot bottlenecks, and asymmetric scaling where fine-grained symbol perception stalls even as high-level reading improves. Together with our 696-concept diagnostic atlas, 7-facet response analysis, and 15-dimension error taxonomy, EduGrade-All establishes a rigorous benchmark for advancing trustworthy educational MLLMs.

\clearpage
\section*{Limitations}
EduGrade-All currently focuses on Chinese K--12 curricula and objective or structured-response exercises; extending the taxonomy to multilingual curricula, open-ended essays, and audio listening tasks remains valuable future work. Curriculum concept tags (D2--D4) are predicted by a high-accuracy multi-label classifier rather than exhaustive manual labeling per exercise, and human verification reflects sequential two-stage review rather than blinded independent re-annotation. In addition, multi-slot grading remains sensitive to output formatting instructions and parser design (Appendix~\ref{app:parsing_stats}), and hosted API checkpoints may evolve over time.

\section*{Ethics and Data Governance}
All homework data are analyzed under institutional authorization with de-identified visual examples. Because authentic student handwriting and page context may contain personally identifiable information (PII), source pages and reviewer identifiers remain restricted, and benchmark distribution follows standard datasheet documentation practices \citep{bender2018statements,gebru2021datasheets}.

\captionsetup{skip=10pt}
\clearpage
\onecolumn
\appendix
\raggedbottom

\section{Benchmark Statistics, Prompt Specification, and Taxonomy Checks}\label{app:benchmark_details}

\subsection{Full Subject and Grade-Band Statistics}\label{app:stats_full}
\begin{table}[!ht]\centering\footnotesize
\setlength{\tabcolsep}{4pt}
\begin{tabular*}{\linewidth}{@{\extracolsep{\fill}}lrrrrrr@{}}
\toprule
Subset / Dimension & Pages & Questions & Slots & Multi-Slot (\%) & Wrong Slots (\%) & D4 Skills\\
\midrule
\textbf{Full Archive} & 8,378 & 28,911 & 96,555 & 52.69 & 13.97 & 1,224\\
\textbf{Common Evaluation Cohort (Main)} & 7,267 & 24,831 & 83,081 & 52.76 & 13.86 & 1,217\\
\textbf{EduGrade-Public (Pub-2K)} & 1,730 & 2,000 & 6,745 & 53.05 & 14.01 & 935\\
\midrule
\emph{By Subject (Main Cohort)} & & & & & & \\
\quad Mathematics & 4,513 & 16,475 & 43,743 & 47.13 & 14.84 & 365\textsuperscript{\dag}\\
\quad Chinese & 1,329 & 3,401 & 23,454 & 88.12 & 9.41 & 51\textsuperscript{\dag}\\
\quad English & 835 & 2,313 & 10,191 & 61.31 & 18.37 & 70\textsuperscript{\dag}\\
\quad Physics & 291 & 860 & 1,687 & 41.16 & 17.61 & 80\textsuperscript{\dag}\\
\quad Chemistry & 113 & 344 & 849 & 35.76 & 18.02 & 41\textsuperscript{\dag}\\
\quad Biology & 98 & 252 & 646 & 29.76 & 13.62 & 21\textsuperscript{\dag}\\
\quad Social Studies & 227 & 634 & 1,151 & 28.71 & 16.94 & 65\textsuperscript{\dag}\\
\quad Safety / Other & 346 & 552 & 1,360 & 34.06 & 15.59 & 3\textsuperscript{\dag}\\
\midrule
\emph{By Grade Band (Main Cohort)} & & & & & & \\
\quad Primary (Grades 1--6) & 5,687 & 18,826 & 69,079 & 58.83 & 12.70 & 500\\
\quad Junior High (Grades 7--9) & 1,614 & 4,951 & 12,026 & 36.42 & 19.03 & 825\\
\quad Senior High (Grades 10--12) & 402 & 895 & 1,731 & 21.56 & 23.92 & 568\\
\quad Unspecified Grade Band & 81 & 159 & 245 & 18.87 & 17.14 & 114\\
\bottomrule
\end{tabular*}
\caption{\textbf{Full dataset composition by cohort, subject, and grade band.} Social Studies groups history, geography, and politics. Safety / Other pools remaining subjects. \textsuperscript{\dag}Well-populated D4 skills ($\ge 30$ questions), grouped by dominant subject (696 total).}
\label{tab:stats_full}
\end{table}

\subsection{Grading Prompt Template and Input Specification}\label{app:prompt_template}
\begin{figure}[!ht]\centering
\includegraphics[width=.86\linewidth]{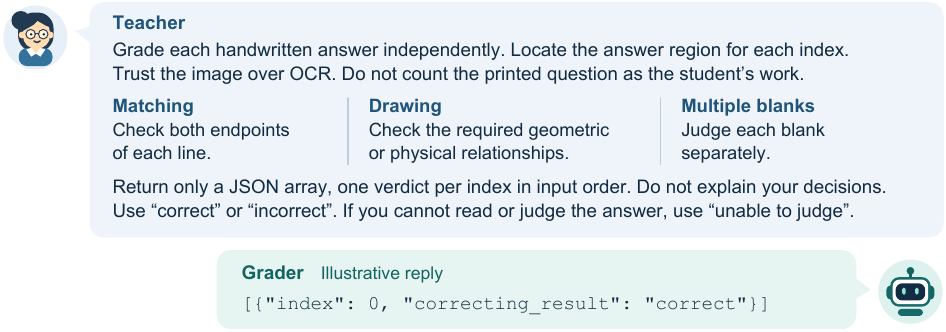}
\caption{\textbf{Grading prompt translated from Chinese.} The dialogue and JSON reply illustrate the task.}
\label{fig:prompt}
\end{figure}
For 22 graders the system message provides the instruction (Figure~\ref{fig:prompt}) and the user supplies the crop followed by the OCR array; for Gemini, the user sends the instruction and OCR array as one text block followed by the crop. Reference solutions and ground-truth labels are omitted. Each array entry provides zero-based \texttt{index}, OCR \texttt{content}, and pixel \texttt{bbox} relative to the upper-left corner (serialized with \texttt{json.dumps}, \texttt{ensure\_ascii=False}). Each requested output object carries an integer \texttt{index} and a \texttt{correcting\_result} (\emph{correct}, \emph{incorrect}, or \emph{unable to judge}), where only the first two count as binary verdicts.

\subsection{Knowledge Graph Coverage and Review Stability}\label{app:outcomes}\label{app:tags}
Table~\ref{tab:facet} summarizes the expert-compiled textbook graph vocabulary (7,293 D1--D4 curriculum nodes plus 191 D6 tags) and observed tag support across cohorts. The multi-label classifier retains tags at threshold 0.5; of 112,272 D3 assignments, 105,181 (93.68\%) co-occur with a graph-valid D2 parent. Table~\ref{tab:reviewrates} summarizes sequential human review agreement across 31,388 paired Archive slots (30,385 in Main, 2,249 in Pub-2K) with 95\% whole-page bootstrap confidence intervals (2,000 resamples).

\begin{table}[!ht]\centering\small
\begin{tabular*}{\linewidth}{@{\extracolsep{\fill}}lrrrrrrr@{}}\toprule
& \multicolumn{1}{c}{Graph} & Archive & \multicolumn{3}{c}{Main} & \multicolumn{2}{c}{Pub-2K}\\
\cmidrule(lr){4-6}\cmidrule(l){7-8}
Dimension & Nodes & Tags & Tags & Questions & Assignments & Tags & Tags$_{30}$\\\midrule
D1 Context & 24 & 23 & 23 & 24,831 & 50,248 & 22 & 7\\
D2 Unit & 215 & 182 & 178 & 24,704 & 45,929 & 152 & 26\\
D3 Topic & 4,182 & 1,392 & 1,357 & 24,508 & 109,140 & 982 & 53\\
D4 Concept & 2,872 & 1,224 & 1,217 & 24,831 & 138,912 & 935 & 92\\
D6 Response facets & 191 & 168 & 162 & 24,831 & 299,638 & 154 & 88\\
\midrule
\quad Response format & 59 & 58 & 55 & 24,795 & 63,600 & 50 & 24\\
\quad Task demand & 26 & 26 & 26 & 24,542 & 52,531 & 26 & 21\\
\quad Required action & 18 & 18 & 18 & 23,156 & 26,107 & 16 & 4\\
\quad Answer layout & 26 & 25 & 24 & 23,644 & 29,552 & 23 & 9\\
\quad Answer content & 13 & 13 & 13 & 24,324 & 40,503 & 13 & 12\\
\quad Stem cues & 22 & 21 & 20 & 24,831 & 54,241 & 20 & 14\\
\quad Grading requirements & 6 & 6 & 5 & 8,009 & 8,273 & 5 & 3\\
\bottomrule\end{tabular*}
\caption{Knowledge graph vocabulary and observed tag support. Tags$_{30}$ counts tags with $\ge 30$ sampled questions. D6 facets overlap. Totals include the 21-tag work-visibility facet (1 zero-variance tag in Main), omitted from the breakdown.}
\label{tab:facet}
\end{table}

\begin{table}[!ht]\centering\small
\begin{tabular}{lrrr}\toprule
Metric & Archive (31,388 slots) & Main (30,385 slots) & Pub-2K (2,249 slots)\\\midrule
Agreement (\%) & 97.98 [97.70, 98.25] & 98.04 [97.75, 98.31] & 97.38 [96.22, 98.31]\\
Cohen's $\kappa$ & .917 [.905, .928] & .919 [.907, .930] & .894 [.853, .930]\\
Final correct (\%) & 99.33 [99.17, 99.47] & 99.32 [99.15, 99.47] & 99.21 [98.49, 99.72]\\
Final wrong (\%) & 90.07 [88.49, 91.63] & 90.48 [88.98, 91.92] & 87.10 [81.76, 91.98]\\
Revised (\%) & 2.02 [1.75, 2.30] & 1.96 [1.69, 2.25] & 2.62 [1.69, 3.78]\\\bottomrule
\end{tabular}
\caption{Sequential human review agreement with 95\% whole-page bootstrap intervals (2,000 resamples).}
\label{tab:reviewrates}
\end{table}

\clearpage
\section{Complete Model Results and Extended Diagnostic Slices}\label{app:extended_results}

\subsection{Model Roster, Settings, and Full Cohort Leaderboards}\label{app:model_meta}\label{app:cohort}
Local open-weight runs used vLLM with bfloat16, temperature zero, and seed zero; all 24 models used a 2,048-token output cap (Table~\ref{tab:runsettings}). Tables~\ref{tab:pubden} and~\ref{tab:cohort} report denominators and archival metrics on Pub-2K (2,000 Q / 6,745 slots) and Main (24,831 Q / 83,081 slots; DeepSeek Flash 1017 covers 24,830 Q).

\begin{table}[!ht]
\centering\footnotesize
\newcommand{\checkpointid}[1]{\textnormal{#1}}
\setlength{\tabcolsep}{3pt}
\begin{tabular*}{\linewidth}{@{\extracolsep{\fill}}l@{\hspace{14pt}}ll@{\hspace{30pt}}l@{\hspace{14pt}}ll@{}}
\toprule
Checkpoint / Request & Setting & Scope & Checkpoint / Request & Setting & Scope\\
\midrule
\checkpointid{Qwen2p5-VL-72B-Instruct} & Local & Both & \checkpointid{qwen3.6-27b} & A & Both\\
\checkpointid{Qwen3-VL-32B-Instruct} & Local & Both & \checkpointid{qwen3.5-397b-a17b} & A & Both\\
\checkpointid{Qwen3-VL-30B-A3B-Instruct} & Local & Both & \checkpointid{qwen3.5-35b-a3b} & A & Both\\
\checkpointid{Qwen3-VL-8B-Instruct} & Local & Both & \checkpointid{deepseek-v4.1-flash-1214} & A & Both\\
\checkpointid{Qwen3-VL-2B-Instruct} & Local & Both & \checkpointid{deepseek-v4.1-flash-1017} & A & Both\\
\checkpointid{InternVL3\_5-8B}\hspace{0.5em}\checkpointid{(9bb6a56)} & Local & Both & \checkpointid{gpt-6.3-astra} & B & Pub\\
\checkpointid{InternVL3\_5-4B}\hspace{0.5em}\checkpointid{(481f6e3)} & Local & Both & \checkpointid{gpt-6.2-sol} & B & Pub\\
\checkpointid{kimi-k3} & A$^*$ & Both & \checkpointid{claude-opus-5-5} & C & Pub\\
\checkpointid{qwen4-max} & A & Both & \checkpointid{claude-haiku-5-5} & C & Pub\\
\checkpointid{qwen3.8-max} & A & Both & \checkpointid{gemini-3.8-flash} & D & Pub\\
\checkpointid{qwen3.8-flash} & A & Both & \checkpointid{gemini-4-carbon} & D & Pub\\
\checkpointid{qwen3.7-flash} & A & Both & \checkpointid{grok-4-1-fast-reasoning} & E & Pub\\
\bottomrule
\end{tabular*}
\caption{Model roster and decoding settings across all 24 evaluated MLLMs. Both = Main and Pub-2K; Pub = Pub-2K only. A: thinking off, temp 0 ($^*$temp omitted for Kimi). B: low reasoning effort. C: service defaults. D: temp 0, thought text excluded. E: temp 0.}
\label{tab:runsettings}
\end{table}

\begin{table}[!ht]\centering\footnotesize
\begin{tabular*}{\linewidth}{@{\extracolsep{\fill}}lrrrrrrrrrr@{}}\toprule
Grader & Slot & Case & IAR & Judged & Complete & $J$ & $F$ & $J/E$ & $F/E$ & Accept\\\midrule
Claude Opus 5.5 & \textbf{94.00} & \textbf{85.09} & 80.09 & 6,683 & 1,972 & 919 & 736 & 97.25 & 77.88 & 86.25\\
GPT-6.3 Astra & 93.87 & 84.94 & 80.69 & 6,628 & 1,959 & 922 & 744 & 97.57 & 78.73 & 86.09\\
GPT-6.2 Sol & 93.45 & 84.00 & 82.97 & 6,640 & 1,963 & 928 & 770 & 98.20 & 81.48 & 86.02\\
Gemini 3.8 Flash & 92.85 & 84.88 & 84.31 & 6,362 & 1,931 & 886 & 747 & 93.76 & 79.05 & 86.07\\
Gemini 4 Carbon & 92.48 & 83.85 & \textbf{87.41} & 5,677 & 1,839 & 802 & 701 & 84.87 & 74.18 & 85.87\\
Qwen3.8 Max & 91.96 & 80.98 & 71.74 & 6,185 & 1,809 & 789 & 566 & 83.49 & 59.89 & 87.24\\
Claude Haiku 5.5 & 91.59 & 80.98 & 65.58 & 5,978 & 1,809 & 796 & 522 & 84.23 & 55.24 & 86.68\\
Qwen4 Max & 90.56 & 78.28 & 68.53 & 6,528 & 1,929 & 896 & 614 & 94.81 & 64.97 & 86.27\\
Kimi K3 & 88.71 & 72.95 & 70.85 & 6,671 & 1,963 & 916 & 649 & 96.93 & 68.68 & 86.27\\
Grok 4.1 Fast Reasoning & 87.31 & 73.89 & 71.65 & 6,440 & 1,900 & 903 & 647 & 95.56 & 68.47 & 85.98\\
Qwen3.7 Flash & 86.54 & 73.40 & 56.41 & 4,494 & 1,455 & 647 & 365 & 68.47 & 38.62 & 85.60\\
Qwen3.8 Flash & 85.98 & 66.25 & 49.61 & 6,624 & 1,929 & 893 & 443 & 94.50 & 46.88 & 86.52\\
Qwen3.5-397B-A17B & 85.72 & 65.89 & 52.46 & 6,722 & 1,982 & 936 & 491 & 99.05 & 51.96 & 86.08\\
Qwen3.6-27B & 84.84 & 64.52 & 57.53 & 6,615 & 1,973 & 930 & 535 & 98.41 & 56.61 & 85.94\\
Qwen2.5-VL-72B & 84.37 & 67.09 & 46.15 & 6,660 & 1,948 & 921 & 425 & 97.46 & 44.97 & 86.17\\
DeepSeek Flash 1214 & 84.01 & 65.77 & 69.15 & 6,629 & 1,943 & 911 & 630 & 96.40 & 66.67 & 86.26\\
DeepSeek Flash 1017 & 83.33 & 63.28 & 63.31 & 6,663 & 1,958 & 924 & 585 & 97.78 & 61.90 & 86.13\\
Qwen3.5-35B-A3B & 82.87 & 61.09 & 51.00 & 6,484 & 1,920 & 904 & 461 & 95.66 & 48.78 & 86.06\\
Qwen3-VL-32B & 81.71 & 61.39 & 59.10 & 6,698 & 1,966 & 929 & 549 & 98.31 & 58.10 & 86.13\\
Qwen3-VL-30B-A3B & 76.29 & 50.56 & 42.65 & 4,796 & 803 & 565 & 241 & 59.79 & 25.50 & 88.22\\
Qwen3-VL-8B & 75.21 & 57.71 & 51.78 & 6,574 & 1,927 & 898 & 465 & 95.03 & 49.21 & 86.34\\
InternVL3.5-8B & 69.86 & 48.92 & 49.14 & 6,373 & 1,756 & 873 & 429 & 92.38 & 45.40 & 86.30\\
Qwen3-VL-2B & 67.80 & 50.77 & 45.33 & 6,628 & 1,942 & 920 & 417 & 97.35 & 44.13 & 86.12\\
InternVL3.5-4B & 67.22 & 45.71 & 52.57 & 6,477 & 1,794 & 894 & 470 & 94.60 & 49.74 & 86.20\\
\bottomrule\end{tabular*}
\caption{\textbf{Full Pub-2K results (2,000 exercises / 6,745 slots).} Of $E=945$ student errors, $J$ receive binary verdicts and $F$ are correctly flagged. Accept is the always-accept baseline on judged slots.}
\label{tab:pubden}\end{table}

\clearpage
\begin{table}[!ht]\centering\footnotesize
\renewcommand{\arraystretch}{1.05}
\setlength{\tabcolsep}{1.4pt}
\begin{tabular*}{\linewidth}{@{\extracolsep{\fill}}lrrrrrrrrrr@{}}\toprule
&\multicolumn{2}{c}{Denominators}&\multicolumn{5}{c}{Grading performance (\%)}&\multicolumn{3}{c}{Knowledge (\%)}\\
\cmidrule(lr){2-3}\cmidrule(lr){4-8}\cmidrule(l){9-11}
Grader & Full Q & Valid slots & Slot & Case & IAR & BA & Miss & D2 & D4 & Tail\\\midrule
Qwen3.8 Max & 22,595 & 76,435 & \textbf{91.30} & \textbf{80.15} & 69.71 & \textbf{82.05} & 8.00 & \textbf{88.62} & \textbf{89.87} & \textbf{81.72}\\
Qwen4 Max & 23,862 & 80,302 & 90.24 & 77.61 & 67.97 & 80.86 & 3.34 & 86.67 & 88.56 & 80.31\\
Kimi K3 & 24,359 & 82,267 & 88.22 & 74.17 & \textbf{70.21} & 80.65 & 0.98 & 83.18 & 85.41 & 73.02\\
Qwen3.7 Flash & 18,435 & 57,021 & 86.23 & 72.60 & 56.05 & 73.76 & 31.37 & 80.57 & 83.62 & 72.25\\
Qwen3.8 Flash & 24,028 & 81,836 & 85.73 & 66.58 & 48.31 & 69.97 & 1.50 & 81.98 & 83.12 & 73.79\\
Qwen3.5-397B-A17B & 24,653 & 82,842 & 85.43 & 66.24 & 51.63 & 71.24 & \textbf{0.29} & 81.12 & 82.59 & 73.07\\
Qwen3.6-27B & 24,420 & 80,738 & 84.93 & 65.99 & 56.79 & 73.13 & 2.82 & 80.54 & 82.38 & 72.74\\
Qwen2.5-VL-72B & 24,220 & 82,149 & 84.38 & 67.25 & 44.10 & 67.43 & 1.12 & 79.39 & 80.69 & 69.76\\
DeepSeek Flash 1214 & 24,121 & 81,776 & 83.48 & 66.70 & 69.12 & 77.44 & 1.57 & 78.73 & 80.02 & 63.58\\
DeepSeek Flash 1017 & 24,152 & 81,877 & 82.97 & 64.50 & 59.08 & 72.93 & 1.45 & 77.94 & 79.52 & 63.23\\
Qwen3.5-35B-A3B & 23,881 & 80,226 & 82.41 & 60.58 & 50.46 & 68.99 & 3.44 & 76.94 & 79.02 & 68.79\\
Qwen3-VL-32B & 24,416 & 82,486 & 80.49 & 61.10 & 55.82 & 70.13 & 0.72 & 74.81 & 76.02 & 62.52\\
Qwen3-VL-30B-A3B & 9,934 & 58,959 & 76.37 & 49.56 & 43.91 & 62.38 & 29.03 & 71.31 & 73.50 & 57.37\\
Qwen3-VL-8B & 23,835 & 80,875 & 74.03 & 57.83 & 50.76 & 64.24 & 2.66 & 70.49 & 72.01 & 59.03\\
InternVL3.5-8B & 21,778 & 78,549 & 70.37 & 51.56 & 48.69 & 61.24 & 5.45 & 67.56 & 67.41 & 52.40\\
Qwen3-VL-2B & 24,052 & 81,384 & 66.35 & 49.09 & 46.90 & 58.17 & 2.04 & 59.72 & 60.33 & 46.64\\
InternVL3.5-4B & 22,268 & 79,546 & 66.23 & 46.56 & 51.11 & 59.86 & 4.25 & 64.54 & 65.37 & 51.29\\
\bottomrule\end{tabular*}
\caption{\textbf{Full Main Cohort archival scores.} Bold marks the best value per column (lower Miss is better).}
\label{tab:cohort}
\end{table}

\FloatBarrier
\subsection{Grade-Band, Subject, and Cross-Model Correlation Breakdowns}\label{app:extended}\label{app:subject_breakdown}
Table~\ref{tab:extended} reports Slot accuracy across grade bands, D2 Macro, and five extended task/response features.

\begin{table}[!ht]\centering\small
\begin{tabular*}{\linewidth}{@{\extracolsep{\fill}}lrrrrrrrrr@{}}\toprule
Grader & Pri. & Jun. & Sen. & D2 & Expr. & Comp. & Multi & Mark & Fig.\\\midrule
Qwen3.8 Max & \textbf{91.43} & \textbf{90.89} & \textbf{88.43} & \textbf{88.62} & \textbf{91.39} & \textbf{88.90} & \textbf{92.16} & \textbf{89.05} & \textbf{86.20}\\
Qwen4 Max & 90.35 & 90.18 & 85.26 & 86.67 & 90.44 & 88.05 & 90.93 & 84.61 & 85.08\\
Kimi K3 & 88.51 & 87.41 & 82.13 & 83.18 & 87.63 & 85.16 & 89.41 & 81.97 & 78.48\\
Qwen3.7 Flash & 86.72 & 84.86 & 78.86 & 80.57 & 87.55 & 84.42 & 87.73 & 85.55 & 81.51\\
Qwen3.8 Flash & 85.93 & 84.97 & 81.38 & 81.98 & 85.80 & 83.40 & 86.25 & 83.93 & 79.82\\
Qwen3.5-397B-A17B & 85.81 & 83.69 & 80.27 & 81.12 & 84.72 & 82.40 & 86.29 & 83.82 & 79.36\\
Qwen3.6-27B & 85.26 & 83.62 & 80.15 & 80.54 & 84.87 & 82.90 & 86.00 & 83.61 & 80.96\\
Qwen2.5-VL-72B & 84.86 & 82.65 & 75.98 & 79.39 & 83.56 & 81.06 & 86.63 & 84.15 & 78.36\\
DeepSeek Flash 1214 & 83.74 & 82.60 & 77.46 & 78.73 & 81.76 & 78.31 & 85.50 & 73.28 & 70.13\\
DeepSeek Flash 1017 & 83.41 & 81.26 & 76.44 & 77.94 & 81.96 & 77.43 & 86.16 & 77.75 & 73.54\\
Qwen3.5-35B-A3B & 82.74 & 81.13 & 77.28 & 76.94 & 81.76 & 79.36 & 84.03 & 79.77 & 75.84\\
Qwen3-VL-32B & 81.12 & 78.32 & 67.80 & 74.81 & 79.80 & 74.87 & 83.31 & 75.97 & 71.97\\
Qwen3-VL-30B-A3B & 77.04 & 72.45 & 63.68 & 71.31 & 79.94 & 68.37 & 80.08 & 70.90 & 69.38\\
Qwen3-VL-8B & 74.24 & 73.61 & 64.76 & 70.49 & 73.92 & 69.34 & 77.03 & 70.45 & 67.44\\
InternVL3.5-8B & 70.72 & 69.12 & 61.38 & 67.56 & 69.66 & 63.76 & 74.68 & 63.49 & 61.63\\
Qwen3-VL-2B & 67.44 & 61.51 & 56.58 & 59.72 & 63.68 & 57.83 & 68.40 & 60.82 & 61.27\\
InternVL3.5-4B & 66.56 & 65.15 & 59.31 & 64.54 & 66.84 & 59.09 & 71.60 & 58.89 & 59.73\\
\bottomrule\end{tabular*}
\caption{Grade-band (Primary, Junior, Senior), D2 Macro, and extended feature Slot accuracies (\%). Remaining columns cover expression conversion, comparison, multiple blanks, visual marks, and diagrams.}
\label{tab:extended}
\end{table}

\clearpage
Table~\ref{tab:subject_breakdown} details per-subject Slot/IAR across the eight subject groups.

\begin{table}[!ht]\centering\footnotesize
\setlength{\tabcolsep}{2pt}\begin{tabular*}{\linewidth}{@{\extracolsep{\fill}}lrrrrrrrr@{}}\toprule
Grader & Math & Chinese & English & Physics & Chem. & Biology & Social & Other\\
\midrule
Kimi K3 & 86.1/69.2 & 91.2/66.5 & 91.3/80.4 & 85.2/62.9 & 86.3/70.2 & 89.5/62.1 & 88.3/66.8 & 86.5/64.1\\
Qwen4 Max & 89.4/66.0 & 91.0/63.8 & 92.4/79.7 & 88.0/62.9 & 90.1/74.3 & 90.8/60.7 & 90.6/69.1 & 90.4/72.2\\
Qwen3.5-397B-A17B & 83.3/49.2 & 89.0/47.0 & 86.7/67.7 & 84.7/51.7 & 82.1/47.1 & 88.2/48.9 & 84.4/42.3 & 84.6/45.0\\
Qwen3.8 Flash & 83.6/43.2 & 88.7/47.6 & 88.2/67.7 & 82.8/46.3 & 84.4/48.3 & 88.7/43.2 & 86.9/47.2 & 84.9/48.0\\
Qwen3.8 Max & 90.0/67.7 & 92.8/64.1 & 93.6/83.8 & 89.8/70.3 & 91.1/79.1 & 91.7/60.5 & 92.0/71.0 & 92.2/77.8\\
Qwen2.5-VL-72B & 81.9/42.7 & 89.5/37.6 & 84.4/61.9 & 81.8/35.8 & 81.1/36.7 & 84.5/24.1 & 84.0/30.5 & 82.1/35.6\\
Qwen3.6-27B & 83.0/54.5 & 87.9/54.0 & 86.6/68.0 & 83.1/57.8 & 85.1/62.9 & 86.4/50.0 & 85.1/54.7 & 84.4/53.6\\
DeepSeek Flash 1214 & 80.5/70.5 & 87.5/58.5 & 87.4/75.9 & 81.0/74.2 & 83.4/69.3 & 87.3/62.4 & 84.9/81.2 & 79.2/64.9\\
DeepSeek Flash 1017 & 80.2/60.8 & 87.0/49.5 & 86.4/65.1 & 80.2/55.7 & 80.3/54.0 & 85.8/41.9 & 84.8/69.1 & 77.9/61.6\\
Qwen3-VL-32B & 77.5/56.0 & 86.1/50.0 & 81.6/63.9 & 78.5/51.2 & 77.5/51.3 & 83.2/54.0 & 77.3/44.0 & 76.9/59.5\\
Qwen3.5-35B-A3B & 79.6/50.0 & 87.2/45.4 & 83.6/63.1 & 79.5/41.4 & 78.7/40.4 & 85.7/35.2 & 82.2/35.4 & 81.8/47.3\\
Qwen3-VL-8B & 72.1/52.4 & 77.2/49.0 & 75.3/50.8 & 75.3/42.6 & 74.1/52.7 & 78.7/47.1 & 74.7/30.7 & 67.8/49.3\\
InternVL3.5-8B & 66.6/53.9 & 78.3/35.8 & 68.1/47.8 & 71.7/42.4 & 64.2/49.6 & 79.1/40.5 & 69.4/35.6 & 68.3/54.9\\
Qwen3-VL-2B & 63.5/48.5 & 73.4/41.0 & 65.1/47.7 & 62.0/43.2 & 54.2/49.3 & 62.8/52.3 & 59.3/44.0 & 66.5/55.0\\
InternVL3.5-4B & 64.4/53.5 & 71.3/44.0 & 62.1/53.9 & 67.7/39.6 & 64.8/50.7 & 73.2/50.0 & 66.5/39.2 & 62.7/57.1\\
Qwen3.7 Flash & 84.6/52.4 & 88.8/52.3 & 87.8/73.1 & 83.0/50.0 & 86.0/60.5 & 90.0/55.1 & 87.7/62.0 & 83.8/53.8\\
Qwen3-VL-30B-A3B & 76.1/42.9 & 79.2/41.0 & 70.8/51.9 & 79.7/30.7 & 71.0/33.7 & 76.0/23.9 & 73.3/39.0 & 68.8/52.3\\
\bottomrule\end{tabular*}
\caption{Slot accuracy / IAR (\%) by subject group on the 24,830 shared questions.}
\label{tab:subject_breakdown}
\end{table}

Table~\ref{tab:d4_corr} presents cross-model Pearson correlations over the 696 D4 knowledge-point profiles.

\begin{table}[!ht]\centering\scriptsize
\setlength{\tabcolsep}{1.5pt}\begin{tabular*}{\linewidth}{@{\extracolsep{\fill}}l*{17}{r}@{}}\toprule
Grader & 1 & 2 & 3 & 4 & 5 & 6 & 7 & 8 & 9 & 10 & 11 & 12 & 13 & 14 & 15 & 16 & 17\\
\midrule
1 Kimi K3 & 1 &  &  &  &  &  &  &  &  &  &  &  &  &  &  &  & \\
2 Qwen4 Max & .76 & 1 &  &  &  &  &  &  &  &  &  &  &  &  &  &  & \\
3 Qwen3.5-397B-A17B & .71 & .60 & 1 &  &  &  &  &  &  &  &  &  &  &  &  &  & \\
4 Qwen3.8 Flash & .76 & .65 & .80 & 1 &  &  &  &  &  &  &  &  &  &  &  &  & \\
5 Qwen3.8 Max & .74 & .71 & .62 & .70 & 1 &  &  &  &  &  &  &  &  &  &  &  & \\
6 Qwen2.5-VL-72B & .64 & .51 & .74 & .75 & .54 & 1 &  &  &  &  &  &  &  &  &  &  & \\
7 Qwen3.6-27B & .70 & .65 & .82 & .79 & .68 & .71 & 1 &  &  &  &  &  &  &  &  &  & \\
8 DeepSeek Flash 1214 & .84 & .72 & .69 & .68 & .70 & .59 & .65 & 1 &  &  &  &  &  &  &  &  & \\
9 DeepSeek Flash 1017 & .82 & .63 & .77 & .73 & .64 & .72 & .74 & .87 & 1 &  &  &  &  &  &  &  & \\
10 Qwen3-VL-32B & .72 & .55 & .73 & .68 & .57 & .79 & .71 & .71 & .79 & 1 &  &  &  &  &  &  & \\
11 Qwen3.5-35B-A3B & .75 & .64 & .83 & .81 & .63 & .77 & .79 & .71 & .80 & .70 & 1 &  &  &  &  &  & \\
12 Qwen3-VL-8B & .62 & .50 & .70 & .57 & .48 & .71 & .68 & .63 & .71 & .80 & .65 & 1 &  &  &  &  & \\
13 InternVL3.5-8B & .58 & .43 & .60 & .50 & .38 & .60 & .54 & .58 & .62 & .70 & .59 & .75 & 1 &  &  &  & \\
14 Qwen3-VL-2B & .38 & .24 & .45 & .36 & .22 & .41 & .43 & .39 & .52 & .57 & .41 & .48 & .47 & 1 &  &  & \\
15 InternVL3.5-4B & .46 & .42 & .48 & .44 & .31 & .55 & .48 & .49 & .55 & .66 & .48 & .69 & .75 & .43 & 1 &  & \\
16 Qwen3.7 Flash & .69 & .62 & .75 & .74 & .64 & .63 & .77 & .64 & .73 & .63 & .76 & .61 & .50 & .33 & .40 & 1 & \\
17 Qwen3-VL-30B-A3B & .35 & .31 & .47 & .33 & .28 & .43 & .36 & .32 & .40 & .54 & .38 & .60 & .61 & .40 & .52 & .36 & 1\\
\bottomrule\end{tabular*}
\caption{Pearson correlations between graders across 696 D4 knowledge-point Slot accuracy profiles.}
\label{tab:d4_corr}
\end{table}

\clearpage
\begingroup
\setlength{\intextsep}{5pt plus 1pt minus 1pt}
\captionsetup{skip=5pt}
\subsection{Qualitative Line-Matching Case Studies and Controlled Format Analysis}\label{app:error_cases}
On the worksheet in Figure~\ref{fig:views}, \emph{left} is the correct answer twice: in~(a) a student writes the character for \emph{left}, whereas in~(b) a line connects a 3D view to \emph{left}. Six of 15 graders accept the written word yet reject the drawn link. Across 44 primary-school line-matching exercises on \emph{views of objects}, Qwen3.8 Max rejects 25.6\% of correct answers versus 10.9\% on weighted fill-ins testing the identical concept.

\begin{figure}[!ht]
\centering
\includegraphics[width=.81\linewidth]{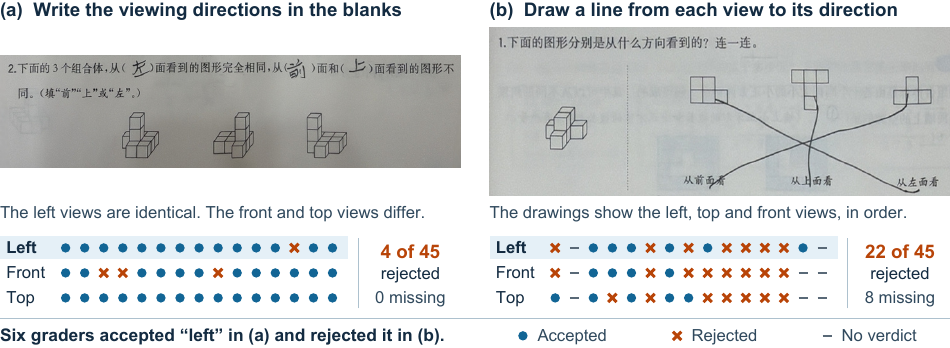}
\caption{\textbf{Same worksheet, same concept, opposite verdicts.} Each column follows one grader across six correct answers. In 8/12 complete pairs, graders falsely reject the line-matching exercise more often than the fill-in exercise (3 tied, 1 lower; 3 with missing entries).}
\label{fig:views}
\end{figure}

\FloatBarrier
Weighting controls to match grade band and slot count across shared strata confirms that line matching elevates false rejections in 128 of 135 grader--concept pairs (median across grader means of 13.27 rejections per 100 correct answers, 95\% CI $[11.10, 16.83]$; Figure~\ref{fig:reject}).

\begin{figure}[!ht]\centering
\includegraphics[width=.81\linewidth]{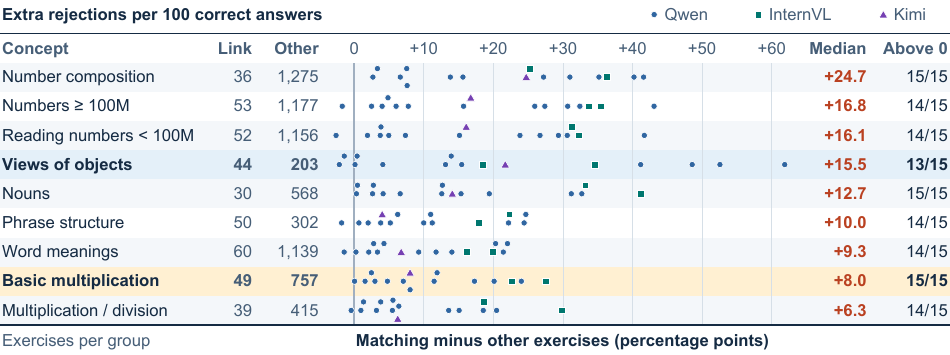}
\caption{\textbf{Excess false rejections on line-matching exercises across nine concepts (128/135 positive grader--concept pairs).} Controls are reweighted to match grade band and slot count.}
\label{fig:reject}
\end{figure}

\FloatBarrier
Selecting the worst format among 44--45 D6 formats using Qwen alone on four folds selects line matching in all five rotations and transfers strongly to Kimi ($+12.85$ pp), InternVL ($+27.47$ pp), and DeepSeek ($+29.28$ pp) on held-out pages (Figure~\ref{fig:transfer}).

\begin{figure}[!ht]\centering
\includegraphics[width=.83\linewidth]{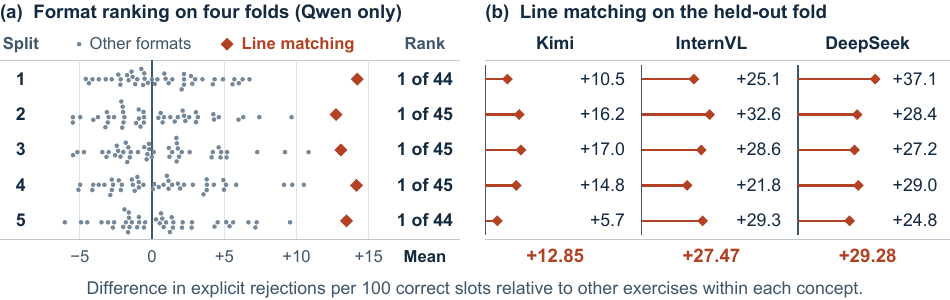}
\caption{\textbf{Cross-family validation of the line-matching bottleneck.} Across all five folds, selecting the worst format via Qwen (left) consistently transfers to large excess rejections in Kimi, InternVL, and DeepSeek on held-out pages (right).}
\label{fig:transfer}
\end{figure}
\endgroup

\clearpage
\section{Output Parsing, Format Sensitivity, and Statistical Contrasts}\label{app:parsing_stats}

\subsection{Parser Sensitivity and Prompt Format Effects}\label{app:raw57}\label{app:prompt60}
Table~\ref{tab:raw57} quantifies how progressively relaxing parsing---from raw strict JSON to stripping Markdown fences and accepting equivalent JSON wrappers---recovers over 10,000 additional verdicts for 14 of the 17 Main graders. Independently, running Qwen2.5-VL-72B and Qwen3-VL-32B on 1,024 sampled exercises (3,471 slots) with bare versus Markdown-fenced JSON instructions flips 4.05\% of jointly judged decisions on 72B ($+8.68$ pp IAR) and 2.82\% on 32B even after fence removal (Table~\ref{tab:prompt60}).

\begin{table}[!ht]\centering\small\setlength{\tabcolsep}{4pt}
\begin{tabular}{@{}lrrrrrrrrr@{}}\toprule
&\multicolumn{3}{c}{Slot accuracy}&\multicolumn{3}{c}{Incorrect-answer recall}&\multicolumn{3}{c}{Missing decisions}\\
\cmidrule(lr){2-4}\cmidrule(lr){5-7}\cmidrule(lr){8-10}
Grader & Raw & Strip & JSON & Raw & Strip & JSON & Raw & Strip & JSON\\\midrule
Kimi K3 & 87.93 & 88.22 & 88.22 & 71.08 & 70.21 & 70.21 & 18.70 & 0.98 & 0.98\\
Qwen4 Max & 90.99 & 90.15 & 90.24 & 67.90 & 67.23 & 67.97 & 23.49 & 10.55 & 3.34\\
Qwen3.5-397B-A17B & -- & 85.43 & 85.43 & -- & 51.63 & 51.63 & 100.00 & 0.30 & 0.29\\
Qwen3.8 Flash & 87.70 & 85.76 & 85.73 & 51.70 & 48.42 & 48.31 & 49.75 & 1.75 & 1.50\\
Qwen3.8 Max & 87.19 & 91.27 & 91.30 & 81.90 & 69.20 & 69.71 & 99.37 & 9.44 & 8.00\\
Qwen2.5-VL-72B & 81.76 & 84.38 & 84.38 & 41.28 & 44.10 & 44.10 & 80.51 & 1.12 & 1.12\\
Qwen3.6-27B & 78.17 & 85.09 & 84.93 & 73.45 & 56.83 & 56.79 & 97.35 & 5.49 & 2.82\\
DeepSeek Flash 1214 & 83.49 & 83.49 & 83.48 & 69.12 & 69.12 & 69.12 & 1.64 & 1.64 & 1.57\\
DeepSeek Flash 1017 & 76.69 & 82.97 & 82.97 & 49.62 & 59.08 & 59.08 & 98.52 & 1.45 & 1.45\\
Qwen3-VL-32B & 80.49 & 80.49 & 80.49 & 55.82 & 55.82 & 55.82 & 0.72 & 0.72 & 0.72\\
Qwen3.5-35B-A3B & 78.47 & 82.63 & 82.41 & 54.85 & 50.03 & 50.46 & 95.82 & 6.26 & 3.44\\
Qwen3-VL-8B & 74.03 & 74.03 & 74.03 & 50.76 & 50.76 & 50.76 & 2.67 & 2.66 & 2.66\\
InternVL3.5-8B & 71.33 & 70.40 & 70.37 & 45.44 & 48.66 & 48.69 & 22.96 & 5.82 & 5.45\\
Qwen3-VL-2B & 66.66 & 66.39 & 66.35 & 47.16 & 46.84 & 46.90 & 19.57 & 2.20 & 2.04\\
InternVL3.5-4B & 50.00 & 66.23 & 66.23 & 66.67 & 51.11 & 51.11 & 99.89 & 4.25 & 4.25\\
Qwen3.7 Flash & 84.77 & 83.79 & 86.23 & 58.19 & 60.63 & 56.05 & 96.92 & 96.43 & 31.37\\
Qwen3-VL-30B-A3B & -- & 76.37 & 76.37 & -- & 43.91 & 43.91 & 100.00 & 29.03 & 29.03\\
\bottomrule\end{tabular}
\caption{Conditional scores and missing rates (\%) on Main under three parser settings (Raw, Markdown Strip, and Compatibility JSON).}
\label{tab:raw57}
\end{table}

\begin{table}[!ht]\centering\small\setlength{\tabcolsep}{4pt}
\begin{tabular}{@{}llrrrrr@{}}
\toprule
Model & Request & Slot & Case & IAR & BA & Miss \\
\midrule
72B & Bare & 86.41 & 70.20 & 37.25 & 65.54 & 1.01\\
72B & Fenced & 85.38 & 68.79 & 45.93 & 68.66 & 0.69\\
32B & Bare & 81.02 & 62.80 & 51.43 & 68.48 & 0.72\\
32B & Fenced & 81.72 & 63.72 & 52.09 & 69.16 & 0.69\\
\bottomrule
\end{tabular}
\caption{Prompt-format sensitivity on 1,024 exercises (outer fences stripped prior to scoring; \%).}
\label{tab:prompt60}
\end{table}

\subsection{Simultaneous Page-Bootstrap Contrasts}\label{app:stress58}
Jointly resampling all 7,267 Main source pages 2,000 times yields a simultaneous 95\% half-width of 3.10 pp across all 315 contrasts (105 model pairs $\times$ 3 metrics; Table~\ref{tab:pairs}). Across the 105 pairs (original 15 models, excluding the two added DeepSeek Flash snapshots), 28 reverse ranking between Slot and IAR, with eight excluding zero simultaneously for both metrics.

\begin{table}[!ht]\centering\small
\begin{tabular}{llrr}\toprule
First grader vs.\ second & Metric & Difference & Simultaneous 95\% interval\\\midrule
Qwen2.5-VL-72B vs.\ Qwen3-VL-32B & Slot & $+3.89$ & $[+0.79,+6.99]$\\
 & Case & $+6.15$ & $[+3.05,+9.25]$\\
 & IAR & $-11.72$ & $[-14.81,-8.62]$\\
\midrule
Kimi K3 vs.\ Qwen4 Max & Slot & $-2.02$ & $[-5.12,+1.07]$\\
 & Case & $-3.44$ & $[-6.54,-0.35]$\\
 & IAR & $+2.23$ & $[-0.86,+5.33]$\\
\midrule
Qwen3-VL-32B vs.\ Qwen3-VL-8B & Slot & $+6.46$ & $[+3.36,+9.56]$\\
 & Case & $+3.27$ & $[+0.17,+6.37]$\\
 & IAR & $+5.06$ & $[+1.96,+8.16]$\\
\bottomrule\end{tabular}
\caption{Selected pairwise contrasts (percentage points) adjusted simultaneously across all 315 Main comparisons.}
\label{tab:pairs}
\end{table}

\FloatBarrier
\subsection{Pub-2K Sampling and Error Attribution Protocol}\label{app:error_attribution}

\paragraph{Sampling and error pool.}
To keep frontier evaluation within budget, Pub-2K uniformly samples 2,000 of the 24,831 Main exercises without replacement (seed 20261216), retaining all 6,745 constituent slots. Across all 24 graders, 152,229 valid binary verdicts (excluding 9,651 non-binary grader--slot pairs) yield 23,300 grading errors---15,600 false rejections and 7,700 false acceptances---spanning 1,758 exercises and 14,176 grader--exercise cases.

\begin{figure}[!ht]
\centering
\includegraphics[width=.85\linewidth]{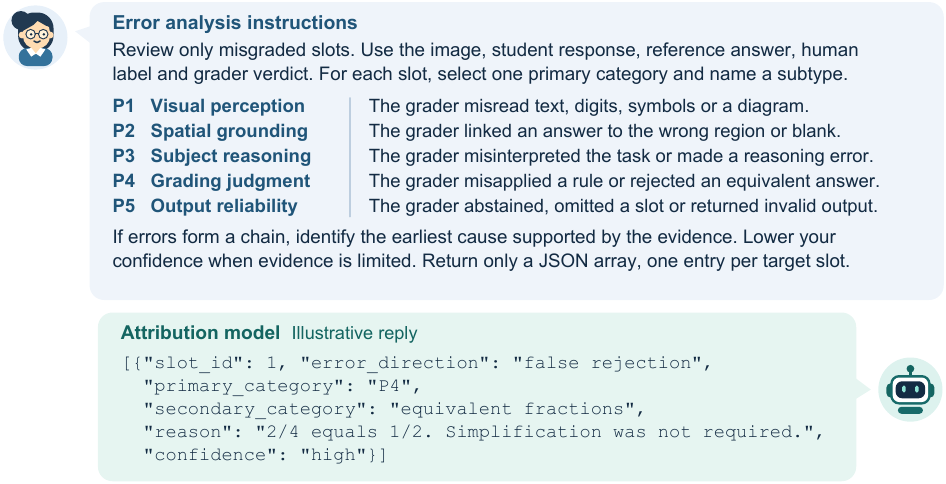}
\caption{\textbf{Error attribution prompt (condensed English translation).} The example illustrates a false rejection of an equivalent fraction.}
\label{fig:failure_prompt}
\end{figure}

\paragraph{Blinded attribution protocol.}
Each grader--exercise case is audited by Qwen3.8 Max (including its own outputs) with grader identities withheld. For every case, the auditor receives the question crop, the indexed OCR array, and---for each disputed slot---the student's transcribed answer, available reference answers and status, acceptable alternatives, human ground-truth label, grader verdict, and error direction (Figure~\ref{fig:failure_prompt}). Post-processing enforces one-to-one alignment by slot index and error direction across all 23,300 errors.

\paragraph{Taxonomy aggregation and shared-slot control.}
Ordered matching rules within each primary category consolidate free-text diagnoses into 30 fine-grained subtypes and the 15 diagnostic axes reported in Figure~\ref{fig:pub2k-error-profiles}, normalized per 1,000 valid binary verdicts per grader. Because attributions reflect post-hoc diagnoses from available grading evidence, all 38 \emph{Output}-axis flags occurring on valid binary verdicts are treated as provisional. Finally, to verify that the Qwen3-VL scaling contrast in Figure~\ref{fig:pub2k-error-profiles}c is not driven by coverage differences, we restrict the comparison to the 6,473 slots jointly judged by all three checkpoints (2B, 8B, 32B): task-interpretation errors (\emph{Reading}) still decline monotonically (33.5 $\rightarrow$ 27.2 $\rightarrow$ 17.9 per 1,000 verdicts), whereas digit and notation errors (\emph{Symbols}) show no consistent reduction (10.5, 9.1, 11.0).

\clearpage
\section{D6 Response-Tag Error Catalog}\label{app:d6_catalog}
\begin{figure}[!ht]
\centering
\includegraphics[page=1,width=.98\linewidth]{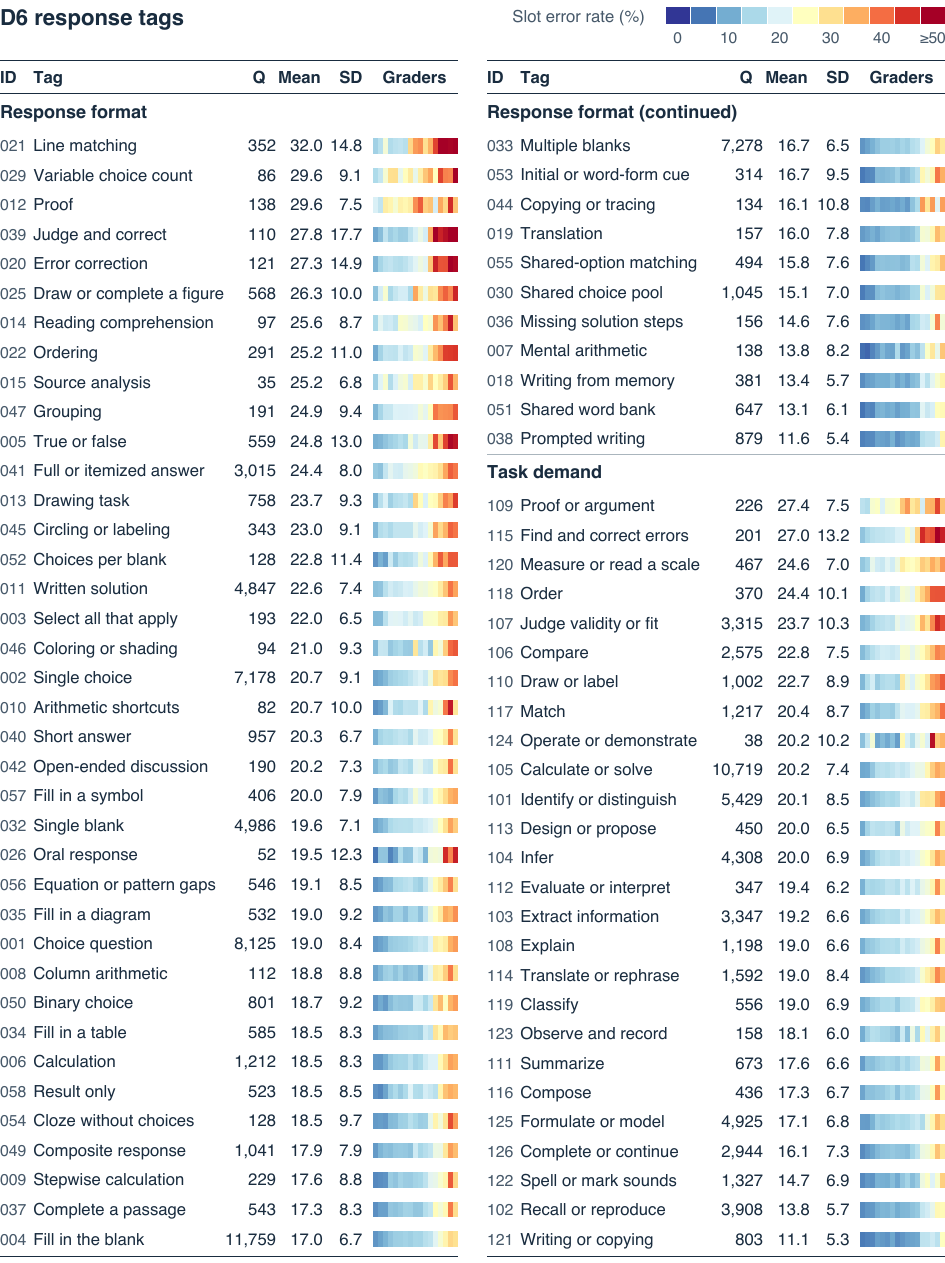}
\caption{\textbf{D6 response-tag error catalog (Part 1, $\ge 30$ questions): Response format and Task demand.}}
\label{fig:d6_catalog_1}
\end{figure}

Figures~\ref{fig:d6_catalog_1} and~\ref{fig:d6_catalog_2} present mean slot error rates and cross-grader standard deviations across 151 D6 tags with $\ge 30$ questions on Main, expanding Figure~\ref{fig:d6-response-tags}.

\clearpage
Figure~\ref{fig:d6_catalog_2} continues the catalog with the six remaining facets. Each row reports the mean slot error rate for one tag and its standard deviation across graders.

\begin{figure}[!ht]
\centering
\includegraphics[page=2,width=.98\linewidth]{D6TagTable.pdf}
\caption{\textbf{D6 response-tag error catalog (Part 2, $\ge 30$ questions): Required action, Answer layout, Answer content, Stem cues, Grading requirements, and Work visibility.}}
\label{fig:d6_catalog_2}
\end{figure}

\end{document}